\documentclass[10pt,twocolumn,letterpaper]{article}

\usepackage[pagenumbers]{cvpr}      %

\usepackage{cuted}   %
\usepackage{caption} %

\usepackage{xspace}
\usepackage{multirow}
\newcommand{\sd}{Seedance~2.0\xspace}

\newcommand{\pB}{Prompt~B\xspace}
\newcommand{\pC}{Prompt~C\xspace}

\renewcommand{\paragraph}[1]{\vspace{.4em}\noindent\textbf{#1}}

\usepackage{enumitem}
\usepackage{amsmath,amssymb}

\definecolor{findingbg}{HTML}{EEF4FA}
\definecolor{findingtitle}{HTML}{244A70}

\newcommand{\finding}[2]{%
  \par\vspace{.35em}\noindent
  \colorbox{findingbg}{%
    \parbox{\dimexpr\linewidth-2\fboxsep\relax}{%
      \small\color{black}%
      \textcolor{findingtitle}{\textbf{Finding #1.}} #2%
    }%
  }%
  \par\vspace{.35em}%
}

\definecolor{cvprblue}{rgb}{0.21,0.49,0.74}
\usepackage[pagebackref,breaklinks,colorlinks,allcolors=cvprblue]{hyperref}

\title{Can Video Generators Simulate Strategic Behavior?}

\author{
Han Yi\thanks{Equal contribution.} \qquad
Yulu Pan\footnotemark[1] \qquad
Gedas Bertasius\\
University of North Carolina at Chapel Hill
}
\date{}

\begin{document}
\maketitle
\begin{abstract}
Planning in multi-agent environments requires anticipating how other agents will respond to alternative actions. Video generation models offer a way to simulate how such alternatives unfold directly from visual observations. In this work, we study whether pretrained video generators can serve as zero-shot simulators of strategic behavior. We use team sports as a testbed that combines complex multi-agent interaction with explicit rules and measurable outcomes. Given a single broadcast frame at a decision point in a basketball or soccer game, a pretrained image-to-video model generates multiple continuations of the play. Domain experts screen the generated continuations for physical and behavioral plausibility, and value models trained on real games estimate the scoring opportunity that each continuation creates. We examine whether the generated continuations are realistic, strategically valuable, and diverse in a study that covers nine video generators, 200 scenes, over 6{,}000 generated continuations, and about 12{,}000 expert annotations. Most generators fail to produce coherent multi-agent plays. 
The strongest model, Seedance~2.0, generates coherent plays for most scenes, but a detailed expert review still finds at least one physical or behavioral error in 34\% of its continuations in basketball and 73\% in soccer.
Even so, with 16 continuations per scene, the best continuation without errors reaches on average 1.54 expected points in basketball and 0.28 expected goals in soccer, compared with 1.02 and 0.08 for the real plays. These results show that pretrained video generators, combined with plausibility screening and value-based selection, can serve as zero-shot simulators of strategic behavior, although realism remains their main limitation. The code and data are available on \href{https://mvp-group.github.io/strategic-video-simulation/}{project page}.
\end{abstract}

\begin{figure*}[t]
\centering
\includegraphics[width=0.9\textwidth]{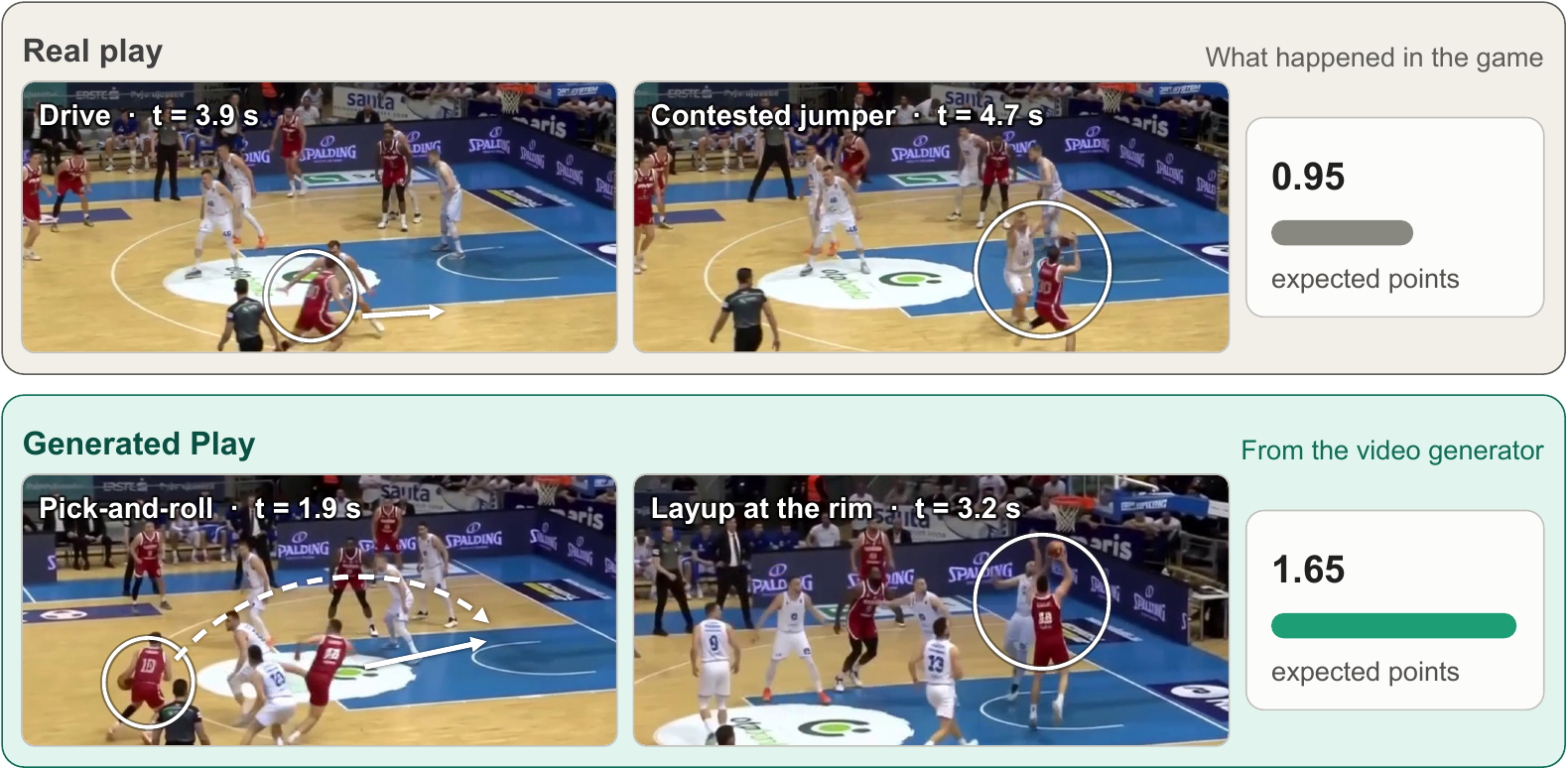}
\caption{\textbf{Simulating strategic behavior.}
From a single broadcast frame at a decision point, a pretrained video generator can produce a continuation that creates a better scoring opportunity than the real play.
In the real play (top), the ball handler drives and takes a contested jumper.
In the generated continuation (bottom), a teammate sets a screen and cuts to the rim, where he receives the pass for a layup.
Our value model scores the generated continuation above the real play (1.65 vs.\ 0.95 expected points).
White circles mark the player with the ball, solid arrows mark player movement, and dashed arrows mark passes.
}
\vspace{-0.2cm}
\label{fig:teaser}
\end{figure*}

\vspace{-0.5cm}
\section{Introduction}
\label{sec:intro}
 
Anticipating how multiple agents will act and respond to one another is central to planning and decision-making. From the same initial situation, different choices lead to different interactions and outcomes. A simulator that generates plausible alternatives from a given situation would make it possible to examine how different choices unfold, compare their consequences, and assess whether a proposed strategy achieves its objective. Such a capability would support counterfactual reasoning in many domains that involve coordinated or competing agents, including team sports, autonomous driving, and multi-robot coordination.
 
Video generation models are a natural candidate for such a simulator because they operate directly on visual observations and do not require a hand-designed state representation or environment model. Pretrained image-to-video models now produce visually realistic continuations from a single frame~\cite{gao2025seedance,wan2025,kong2024hunyuanvideo,hacohen2024ltx} and are increasingly studied as simulators of the physical world~\cite{brooks2024sora,bruce2024genie,nvidia2025cosmos}. Simulating strategic behavior, however, requires more than visual realism and physical plausibility.

We argue that a strategic simulator must satisfy three requirements. First, the generated behavior must be \emph{realistic}, with agents that move and interact plausibly, teammates that coordinate, and opponents that react to one another. Second, it must be \emph{strategically valuable}, meaning that at least some of the generated strategies are effective at achieving the agents' objective. Third, it must be \emph{diverse}, so that repeated sampling from the same initial frame produces continuations in which the agents pursue different strategies. The first requirement is already challenging for current video generation models~\cite{pan2026svi}. The other two requirements have not been evaluated, since existing video generation benchmarks focus on visual quality, physical plausibility, and prompt following, mostly for a single subject or a few objects~\cite{huang2024vbench,motamed2025physicsiq,sun2024t2vcompbench,zheng2025vbench2}. It therefore remains unknown whether pretrained video generators can serve as zero-shot simulators of strategic behavior, which is the central question of our work.

Answering this question requires a domain in which many agents interact strategically and in which all three requirements can be measured. Team sports provide such a testbed, and we focus on basketball and soccer. In both sports, ten or more players coordinate with their teammates and compete against their opponents. Explicit rules and well-understood norms of play give domain experts clear criteria for judging whether generated behavior is realistic. Strategies unfold through observable actions such as passes, dribbles, and shots, which makes it possible to distinguish different strategies directly in the video. Every attacking play has a well-defined objective, which is to create a high-quality scoring opportunity, so the value of a strategy can be quantified by the scoring opportunity that it creates.

Using this testbed, we conduct a systematic empirical study of pretrained video generators as zero-shot simulators of strategic behavior (Figure~\ref{fig:teaser}). Given a single broadcast frame at a decision point, an image-to-video model generates multiple continuations of the play without any task-specific fine-tuning. Domain experts screen every continuation for physical and behavioral errors, such as players that vanish or defenders that remain passive, and we analyze only the continuations that they judge to be realistic. Value models trained on real games then estimate the scoring opportunity that each continuation creates, in expected points for basketball and expected goals for soccer. We use these estimates to select the best continuation and compare it with the real play that followed the same frame. In total, our study covers nine video generators, over 6{,}000 generated continuations, and about 12{,}000 expert annotations.

Our study leads to three main findings. First, most current video generators fail to produce coherent multi-agent plays. 
Seedance~2.0 is the strongest model and produces a coherent play for most scenes. Even so, the expert screening finds physical or behavioral errors in 34\% of its basketball continuations and 73\% of its soccer continuations.
Second, the generated strategies are valuable. With 16 continuations per scene, the best continuation without errors reaches on average 1.54 expected points in basketball and 0.28 expected goals in soccer, compared with 1.02 and 0.08 for the real plays. Third, the continuations without errors are diverse. Of the 16 continuations of a scene, 10.6 are free of errors in basketball and 4.3 in soccer on average. They follow 6.4 different strategies in basketball and 2.9 in soccer. Together, these findings show that pretrained video generators, combined with plausibility screening and value-based selection, can serve as zero-shot simulators of strategic behavior, although realism remains their main limitation.

\paragraph{Contributions.}
(1) We present the first systematic study of pretrained video generators as zero-shot simulators of strategic behavior. (2) We show that most current video generators fail to produce coherent multi-agent plays, and that the realistic continuations of the strongest model create better scoring opportunities than the real plays and follow diverse strategies. (3) We release our evaluation data, protocol, and expert annotations to support reproducible comparisons with future video generators.

\begin{figure*}[t]
  \centering
  \includegraphics[width=\textwidth]{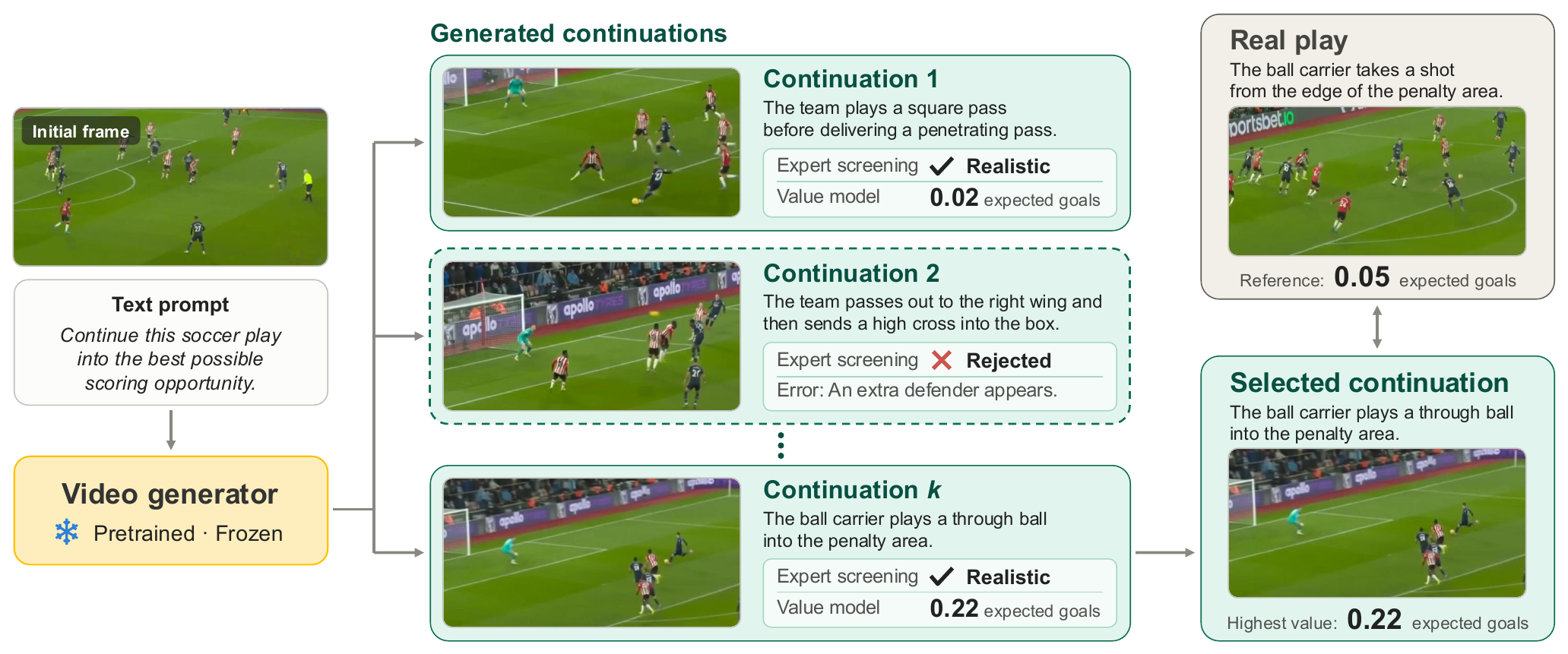}
    \caption{\textbf{Empirical study design.} Given an initial frame and a text prompt, a pretrained video generator samples $k$ continuations of the play. Domain experts screen every continuation and reject those with physical or behavioral errors. A value model then estimates the scoring opportunity that each remaining continuation creates, and we compare the highest-valued continuation with the real play.}
  \label{fig:pipeline_overview}
  \vspace{-0.2cm}
\end{figure*}

\section{Related Work}
\label{sec:related}

\paragraph{Video generators as simulators.}
Pretrained image-to-video models generate visually realistic continuations from a single frame~\cite{gao2025seedance,wan2025,kong2024hunyuanvideo,hacohen2024ltx}, motivating their study as world simulators~\cite{brooks2024sora,nvidia2025cosmos}. Video generation has also been used for decision making, for example, to learn controllable environments from unlabeled videos~\cite{bruce2024genie} or to generate a video plan from a language goal~\cite{du2023unipi}. These works mainly concern the physical dynamics of a scene or the actions of a single agent. In contrast, we study strategic behavior, in which many agents coordinate and compete toward an objective, and we ask whether pretrained generators can simulate it without task-specific fine-tuning.

\paragraph{Evaluating video generators.}
Existing benchmarks evaluate visual quality and temporal consistency~\cite{huang2024vbench,liu2024evalcrafter}, compositional prompt following~\cite{sun2024t2vcompbench,li2024genaibench}, and intrinsic faithfulness, such as human fidelity and commonsense~\cite{zheng2025vbench2}. Physics-focused studies show that a convincing appearance does not imply physically valid behavior~\cite{motamed2025physicsiq,bansal2024videophy,kang2024farworld}. These benchmarks mostly consider a single subject or a few objects and score each video on its own. In a multi-agent play, realism also depends on behavior, for example, on whether the defense reacts to the attack. We therefore rely on domain experts to evaluate the generated continuations, as prior work relies on film professionals to judge cinematic control~\cite{chatterjee2025cinemetrics}, and we compare every continuation with the real play of the same scene.

\paragraph{Multi-agent simulation in sports.}
Team sports are an established testbed for video understanding, with benchmarks and methods for action spotting~\cite{giancola2018soccernet,deliege2021soccernetv2,xarles2024tdeed}, skill estimation~\cite{pan2025basket}, and strategic reasoning~\cite{pan2026svi}. Simulating how a play could unfold has mostly relied on player tracking data. Prior work models coordinated team behavior~\cite{le2017coordinated}, simulates how a typical defense would have moved~\cite{le2017ghosting}, and generates multi-agent trajectories and team tactics~\cite{felsen2018where,rao2026gentac}. These methods operate on player positions and do not generate video. Closest to our work, SVI-Bench~\cite{pan2026svi} evaluates video generation conditioned on prescribed trajectories or on goals with spatial constraints. We study the complementary setting in which a pretrained generator receives only an initial frame and a text prompt, and we ask whether the plays it generates are realistic, strategically valuable, and diverse.

\paragraph{Valuing scoring opportunities.}
Sports analytics separates the quality of a scoring opportunity from the outcome of an individual shot. Expected-goals models estimate the probability that a soccer shot scores~\cite{lucey2015quality,anzer2021goal}, expected possession value models evaluate evolving game states~\cite{cervone2016multiresolution,fernandez2021framework}, and VAEP values individual actions by how they change the probabilities of scoring and conceding~\cite{decroos2019vaep}. These models take tracking or event data from real games as input, which generated videos do not provide. We therefore estimate expected points and expected goals at the moment of the shot directly from video. The same value model scores the generated continuations and the real plays, so their values are directly comparable, and we verify that its estimates agree with human judgment for both (\cref{sec:value_model}).

\paragraph{Inference-time sampling and selection.}
Generating multiple candidates and selecting among them improves the output at the cost of additional inference-time computation in language models~\cite{brown2024monkeys}, image generation~\cite{li2024genaibench,ma2025inferencetime}, and video generation~\cite{liu2025videot1,yuan2026wmreward}. In visual generation, these methods select for visual quality, prompt alignment, or physical plausibility. We select for the estimated value of the scoring opportunity, an objective defined by the task. This objective makes realism screening necessary, since an error such as a passive defense creates an easy scoring opportunity and would otherwise be selected. We also test whether the resulting gain over the real play is produced by the prompt or inflated by the selection itself (\cref{sec:improvement}).

\section{Empirical Study Design}
\label{sec:setup}

Starting from a single frame of a real play (\cref{sec:situations}), a pretrained video generator samples multiple continuations (\cref{sec:generation}). Domain experts screen the continuations and remove the unrealistic ones (\cref{sec:filter_definitions}). A value model then estimates the scoring opportunity that each remaining continuation creates, which allows us to select the best continuation and to compare it with the real play (\cref{sec:value_model}). \Cref{fig:pipeline_overview} illustrates the pipeline. Implementation details for every component are provided in the supplementary material.

\subsection{Evaluation Data}
\label{sec:situations}

Our evaluation set contains 100 basketball scenes and 100 soccer scenes. Each scene is a broadcast clip of an attacking sequence that ends in a shot. The basketball scenes come from 89 games across five leagues, and the soccer scenes come from 40 games in SVI-Bench~\cite{pan2026svi} and SoccerNet~\cite{giancola2018soccernet}. For each scene, an expert selects a decision point $t_0$ at which occlusion between players is minimal and the player in possession is clearly identifiable. The expert also marks the time $t_{\mathrm{shot}}$ at which the ball leaves the shooter, and a second annotator independently checks both annotations. The frame at $t_0$, the \emph{initial frame}, is the only visual input to the generator. The remainder of the clip from $t_0$ to $t_{\mathrm{shot}}$, the \emph{real play}, serves as the reference for the generated continuations. The real play shows one way in which the attack could unfold from $t_0$, so a generated continuation is not expected to reproduce it.

\subsection{Video Generation}
\label{sec:generation}
 
Given the initial frame and a text prompt, a pretrained image-to-video model generates a continuation of about five seconds. Repeated sampling with the same frame and prompt yields $k$ continuations.

We use three prompts. The \emph{neutral prompt} (Prompt~A) asks the model to continue the play. We use it to compare nine image-to-video models, with one continuation per model and initial frame (\cref{sec:quality}). All other experiments use the strongest of these models, \sd{}. The \emph{outcome-directed prompt} (Prompt~B) asks the model to continue the play into the best possible scoring opportunity. We sample $k=16$ continuations per initial frame with this prompt and use them in our realism, diversity, and value analyses (\cref{sec:quality,sec:diversity,sec:improvement}). A third prompt (Prompt~C) describes the real play, which allows us to re-simulate it in \cref{sec:improvement}. In total, we generate 6{,}120 continuations.

\subsection{Expert Screening and Annotation}
\label{sec:filter_definitions}
\label{sec:criteria}

Video generators often produce implausible outputs, and analyzing the strategy or the value of such outputs is not meaningful. For example, a defense that stops defending makes almost any shot look like a good scoring opportunity. A domain expert for each sport therefore reviews every continuation generated by \sd{} and records all errors that it contains. These include physical errors, such as players that appear or disappear and implausible ball or player motion, and behavioral errors, such as an unrealistically passive defense and rule violations. We consider a continuation \emph{realistic} only if it contains no error. The realism analysis of \sd{} in \cref{sec:quality} uses all continuations, and the diversity and value analyses in \cref{sec:diversity,sec:improvement} use only the realistic ones. This screening reduces the influence of generation errors, but it cannot guarantee that every remaining continuation is physically valid.

For each continuation, the experts also describe the sequence of actions that leads to the shot, for example, a pass to the wing followed by a low cross in soccer. Continuations of the same scene that follow the same strategy receive the same description. We use these descriptions as strategy labels, which allows us to count the distinct strategies that the generator produces for each scene (\cref{sec:diversity}).

\subsection{Value Estimation}
\label{sec:value_model}
 
We measure the value of a play by the quality of the scoring opportunity at the moment of the shot, using two standard measures from sports analytics. In basketball, we use expected points, the probability of making the shot multiplied by its point value~\cite{cervone2016multiresolution}. In soccer, we use expected goals, the probability that the shot results in a goal~\cite{anzer2021goal}. Both are independent of whether the shot was actually made.

We estimate both measures from video in two steps. We first use T-DEED~\cite{xarles2024tdeed}, a temporal action-spotting model, to locate the moment of the shot. Given the frames that lead up to this moment, a sport-specific value model then predicts how likely the shot is to succeed. Since these frames do not show the outcome, the prediction reflects the quality of the scoring opportunity that the play creates. The value models use DINOv3 features~\cite{simeoni2025dinov3} and are trained on real games, with Wyscout expected-goals labels~\cite{wyscout} for soccer and a teacher based on SportVU data~\cite{sportvu} for basketball.
 
We verify the reliability of these estimates in three ways. First, the shot detector reaches an F1 score of 0.97 on held-out basketball games. Second, the predictions of the value models correlate strongly with their training targets on validation data, with Pearson $r=0.755$ in soccer and $r=0.765$ in basketball. Third, we test whether the value models agree with human judgment on both real and generated videos. Three reviewers per sport compare 50 pairs of shots, each pair either real or generated, and select the better scoring opportunity or mark the pair as indistinguishable. Among the pairs with a preference, the reviewers agree with the value model in 81\% of the basketball pairs and 86\% of the soccer pairs. The agreement is similar for real and generated shots (79\% and 82\% in basketball, 84\% and 88\% in soccer) and increases with the gap in predicted value. These results indicate that the value models rank scoring opportunities reliably, on generated videos as well as on real ones. %

\section{Realism of Generated Plays}
\label{sec:quality}
\label{sec:results}

We first ask whether current video generators produce realistic continuations. We compare nine models and identify the strongest one (\cref{sec:model_comparison,sec:behavior_similarity}). We then analyze how often this model generates realistic continuations and which errors it makes (\cref{sec:failures}).

\begin{table}[t]
\centering
\caption{\textbf{Realism comparison of nine video generators.} Scene consistency (SC) and entity preservation (EP) are automatic metrics of visual consistency. The human pass rate (HPR, in \%) is the percentage of continuations that two human annotators judge to show a coherent play. Each model generates one continuation per scene with the neutral prompt. The first row reports the automatic metrics for the real plays. Bold indicates the best generated result in each sport. \sd{} is the strongest model while six of the nine models have a human pass rate lower than 7\%.}
\label{tab:models}
\footnotesize
\setlength{\tabcolsep}{2.5pt}
\resizebox{\linewidth}{!}{%
\begin{tabular}{@{}lcccccc@{}}
\toprule
& \multicolumn{3}{c}{Basketball} & \multicolumn{3}{c}{Soccer} \\
\cmidrule(lr){2-4}\cmidrule(lr){5-7}
Model & SC$\uparrow$ & EP$\uparrow$ & HPR$\uparrow$ & SC$\uparrow$ & EP$\uparrow$ & HPR$\uparrow$ \\
\midrule
Real plays & 0.969 & 0.989 & -- & 0.965 & 0.975 & -- \\
\midrule
\multicolumn{7}{@{}l}{\emph{Closed models}} \\
\sd~\cite{bytedance2026seedance2} & \textbf{0.958} & \textbf{0.961} & \textbf{82.5} & \textbf{0.956} & \textbf{0.937} & \textbf{70.0} \\
Wan~3.0~\cite{alibaba2026wan3} & 0.947 & 0.920 & 56.5 & 0.941 & 0.824 & 50.0 \\
Seedance~2.5~\cite{bytedance2026seedance25} & 0.859 & 0.580 & 40.0 & 0.907 & 0.750 & 50.0 \\
Grok Imagine Video~1.5~\cite{xai2026grok} & 0.914 & 0.859 & \phantom{0}7.0 & 0.900 & 0.852 & \phantom{0}2.5 \\
MiniMax~H3~Max~\cite{fal2026h3max} & 0.784 & 0.512 & \phantom{0}0.0 & 0.814 & 0.502 & \phantom{0}0.0 \\
\midrule
\multicolumn{7}{@{}l}{\emph{Open models}} \\
MiniMax-H3~Base~\cite{minimax2026h3} & 0.910 & 0.878 & \phantom{0}3.0 & 0.913 & 0.848 & \phantom{0}0.0 \\
Wan~2.2~\cite{wan2025} & 0.955 & 0.860 & \phantom{0}1.0 & 0.948 & 0.889 & \phantom{0}0.0 \\
HunyuanVideo~1.5~\cite{tencent2025hunyuan15} & 0.923 & 0.740 & \phantom{0}1.0 & 0.953 & 0.831 & \phantom{0}0.0 \\
LTX-2~19B~\cite{lightricks2026ltx2} & 0.953 & 0.731 & \phantom{0}0.0 & 0.947 & 0.751 & \phantom{0}0.0 \\
\bottomrule
\end{tabular}%
}
\vspace{-0.2cm}
\end{table}

\subsection{Comparison of Video Generators}
\label{sec:model_comparison}

We compare nine recent image-to-video models, five closed (\sd{}, Seedance~2.5, Wan~3.0, MiniMax~H3~Max, and Grok Imagine Video~1.5) and four open (Wan~2.2, HunyuanVideo~1.5, LTX-2~19B, and MiniMax-H3~Base). Each model generates one continuation per scene with the neutral prompt (Prompt~A). We first evaluate these continuations with two automatic metrics of visual consistency. \emph{Scene consistency} (SC) measures the stability of appearance within a continuation with whole-frame DINO features, following VBench~\cite{huang2024vbench}. \emph{Entity preservation} (EP) measures whether the players in the initial frame persist throughout the continuation, based on player tracks. Since these metrics capture only visual consistency, two annotators also judge independently whether each continuation shows a coherent play or is visibly broken. We report the \emph{human pass rate} (HPR), which is the percentage of continuations that the annotators judge to be coherent, averaged over the two annotators. The agreement between the two annotators is high, with a Cohen's $\kappa$ of 0.83 in basketball and 0.88 in soccer. Implementation details and per-annotator results are provided in the supplementary material.

\begin{figure*}[t]
  \centering
  \includegraphics[width=1\textwidth]{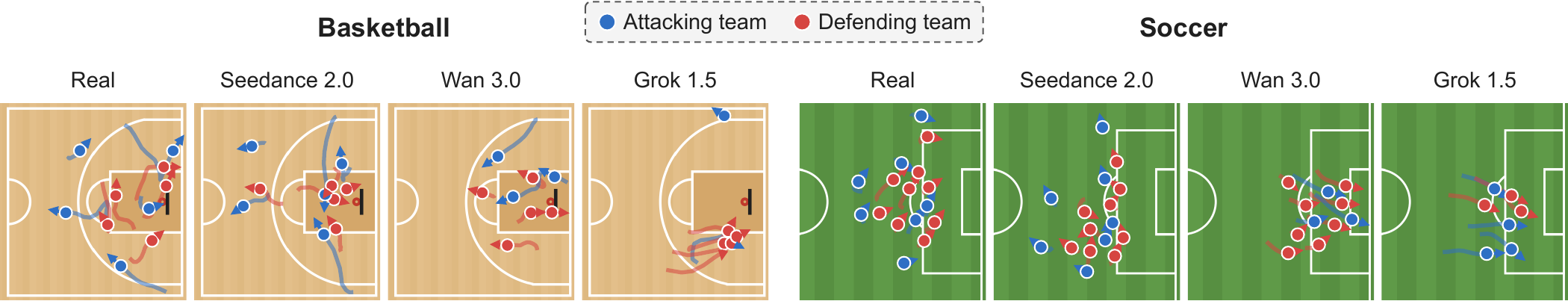}
\caption{\textbf{Player trajectories in real plays and generated continuations.} For one basketball scene (left) and one soccer scene (right), we show the real play and one continuation from each of three models, all starting from the same initial frame. Circles mark the final player positions, trails show the paths over the preceding 2\,s, and arrows show the direction of motion. Fewer players appear for Wan~3.0 and Grok Imagine Video~1.5 because their camera moves closer to the play. We observe that the players of \sd{} remain spread out as in the real play and that the visible players of the other two models form tighter groups.}
  \label{fig:motion_courtview}
  \vspace{-0.4cm}
\end{figure*}

\Cref{tab:models} shows that \sd{} is the strongest model. It achieves the highest scene consistency and entity preservation in both sports, close to the values of the real plays. It also has the highest human pass rate, with 82.5\% in basketball and 70.0\% in soccer. The more recent Seedance~2.5 reaches only 40.0\% and 50.0\%, because it frequently introduces abrupt zooms and camera cuts that move players out of view and interrupt the action. These cuts also lower its entity preservation.

Most of the other models rarely produce a coherent play. Six of the nine models have a human pass rate of at most 7.0\% in basketball and 2.5\% in soccer. Some of these models still score well on the automatic metrics. For example, Wan~2.2 reaches a scene consistency of 0.955 in basketball, close to the 0.958 of \sd{}, but the annotators judge only 1.0\% of its basketball continuations to be coherent. A third metric, feature similarity~\cite{pan2026svi}, varies little across the nine models and is reported in the supplementary material. High visual consistency therefore does not guarantee a coherent play, which makes human evaluation essential for assessing multi-agent behavior.

\begin{table}[t]
\centering
\caption{\textbf{Similarity to real player behavior.} Distribution-similarity scores ($1-D$) for six motion statistics. SD, Wan, and Grok denote \sd{}, Wan~3.0, and Grok Imagine Video~1.5. \emph{Real} compares 100 additional real plays per sport with the real plays of our scenes. Bold indicates the highest score among the three models. The last row reports how many of the 100 videos satisfy the tracking conditions. $^\dagger$Based on only 10 continuations. We observe that \sd{} matches real player behavior most closely, with the highest score in ten of the twelve comparisons.}
\label{tab:motion_distribution}
\small
\setlength{\tabcolsep}{2pt}
\resizebox{\linewidth}{!}{%
\begin{tabular}{@{}lrrrrrrrr@{}}
\toprule
& \multicolumn{4}{c}{Basketball}
& \multicolumn{4}{c}{Soccer} \\
\cmidrule(lr){2-5}\cmidrule(lr){6-9}
Statistic & SD & Wan & Grok & Real & SD & Wan & Grok$^\dagger$ & Real \\
\midrule
Player speed
& \textbf{0.78} & 0.72 & 0.66 & 0.89
& \textbf{0.90} & 0.89 & 0.60 & 0.91 \\
Stretch index
& \textbf{0.69} & 0.47 & 0.47 & 0.77
& \textbf{0.76} & 0.66 & 0.44 & 0.91 \\
Stretch-index rate
& \textbf{0.71} & \textbf{0.71} & 0.46 & 0.93
& 0.85 & \textbf{0.87} & 0.51 & 0.90 \\
Centroid speed
& \textbf{0.72} & 0.49 & 0.19 & 0.83
& 0.91 & \textbf{0.93} & 0.55 & 0.94 \\
Synchronization
& \textbf{0.89} & 0.76 & 0.30 & 0.90
& \textbf{0.89} & 0.81 & 0.72 & 0.93 \\
Nearest opponent
& \textbf{0.93} & 0.85 & 0.76 & 0.94
& \textbf{0.90} & 0.81 & 0.78 & 0.83 \\
\midrule
Valid videos & 97 & 78 & 40 & 100 & 81 & 60 & 10 & 100 \\
\bottomrule
\end{tabular}%
}
\vspace{-0.4cm}
\end{table}

\subsection{Similarity to Real Player Behavior}
\label{sec:behavior_similarity}

We next test whether the players in the generated continuations move like real players. This analysis requires continuous player tracks. We therefore exclude Seedance~2.5, whose camera cuts interrupt the tracks.
We analyze \sd{}, Wan~3.0, and Grok Imagine Video~1.5, which have the highest human pass rates among the other models in \cref{tab:models}.
As a reference, we also compare 100 additional real plays per sport with the real plays in the evaluation set.
We project the player tracks onto the court or pitch and compute six statistics following GenTac~\cite{rao2026gentac}, such as the player speed, the spread of the formation, and the distance to the nearest opponent. For each statistic, we compare its distribution over the generated continuations with its distribution over the real plays. We report $1-D$, where $D$ is the two-sample Kolmogorov--Smirnov statistic~\cite{hodges1958significance}, so a higher score indicates a closer match. The tracking conditions are in the supplementary material.

\Cref{tab:motion_distribution} shows that \sd{} matches real player behavior most closely, with the highest score in ten of the twelve comparisons. On several statistics, its scores are close to the real-versus-real reference, for example, for the distance to the nearest opponent in basketball (0.93, compared with 0.94). The remaining differences are systematic. In basketball, all three models produce more compact formations and faster movement of the formation center than the real plays. These differences are largest for Grok Imagine Video~1.5, whose players tend to move together in the same direction. \Cref{fig:motion_courtview} shows one scene per sport. In both scenes, the players of \sd{} remain spread out as in the real play, and the visible players of the other two models form tighter groups. Based on these results and those in \cref{sec:model_comparison}, we use \sd{} in all later experiments.

\subsection{Error Analysis of \sd{}}
\label{sec:failures}

The human evaluation in \cref{sec:model_comparison} assigns one overall judgment to each continuation, which allows us to compare nine models. For the strongest model, \sd{}, we now analyze the individual errors. We use the 16 continuations per scene that \sd{} generates with the outcome-directed prompt (Prompt~B), 1{,}600 per sport. As described in \cref{sec:filter_definitions}, a domain expert for each sport reviews every continuation and records all physical and behavioral errors.

\begin{table}[t]
\centering
\caption{\textbf{Errors of \sd{} recorded by domain experts.} Percentage of the 1{,}600 continuations per sport that contain each error. A continuation can contain several errors. Bold indicates the most common error in each sport. We observe that physical errors are more frequent in soccer and that a passive defense is the most common behavioral error in both sports.}
\label{tab:errors}
\vspace{-0.2cm}
\small
\setlength{\tabcolsep}{4pt}
\resizebox{\linewidth}{!}{%
\begin{tabular}{@{}lrr@{}}
\toprule
& \multicolumn{2}{c}{Continuations (\%)} \\
\cmidrule(l){2-3}
Error & Basketball & Soccer \\
\midrule
\multicolumn{3}{@{}l}{\emph{Physical errors}}\\
Players appear, vanish, or change identity & \textbf{17} & 23 \\
Implausible ball physics & 6 & \textbf{31} \\
Implausible player motion or body pose & 3 & 20 \\
Abrupt camera transition & 2 & 4 \\
\midrule
\multicolumn{3}{@{}l}{\emph{Behavioral errors}}\\
Unrealistically passive defense & 14 & 26 \\
Attack on the wrong basket or goal & 2 & 8 \\
Rule violation & 2 & 1 \\
\midrule
At least one error & 34 & 73 \\
\bottomrule
\end{tabular}%
}
\vspace{-0.4cm}
\end{table}

\Cref{tab:errors} reports how often each error occurs. We group the errors into two types. Physical errors, such as a player who vanishes, violate the physical consistency of the scene. Behavioral errors, such as a defense that stops defending, are implausible player actions in an otherwise coherent play.

Among the physical errors, the most common one in basketball is that players appear, vanish, or change identity (17\%). Every physical error is more frequent in soccer than in basketball. Implausible ball physics, where the ball follows an unnatural trajectory, disappears, or is duplicated, affects 31\% of the continuations in soccer and 6\% in basketball. Implausible player motion or body poses affect 20\% of the continuations in soccer and 3\% in basketball. We attribute these differences to the larger number of players in soccer and to the wider camera view, which makes both the players and the ball much smaller.

Among the behavioral errors, the most common one is an unrealistically passive defense, which affects 14\% of the continuations in basketball and 26\% in soccer. This error matters most for our study. A passive defense creates unrealistically easy scoring opportunities, so a play can appear more valuable than it would be against a real defense. The outcome-directed prompt makes this error more likely. In soccer, a passive defense appears in 26\% of the continuations with this prompt, compared with 8\% with the neutral prompt. The experts therefore check the defense in every continuation, and we exclude every continuation with a passive defense from the value analysis. As a result, every scoring opportunity that we evaluate in \cref{sec:diversity} is created against a defense that an expert considers realistic.

In total, 34\% of the basketball continuations and 73\% of the soccer continuations contain at least one error. These numbers are higher than the failure rates in \cref{sec:model_comparison} because the experts also record errors in otherwise coherent plays, such as a passive defense. We exclude all continuations that contain errors from the diversity and value analyses, which leaves on average 10.6 of the 16 continuations per scene in basketball and 4.3 of 16 in soccer. A separate study with three experts per sport confirms that most of these continuations are plausible. This study and the complete error taxonomy are provided in the supplementary material.

\finding{1 (Realism)}{Most current video generators fail to produce coherent multi-agent plays, and visual-consistency metrics do not reveal these failures. The strongest model, \sd{}, generates coherent plays for most scenes. However, a detailed expert review still finds at least one physical or behavioral error in 34\% of its continuations in basketball and 73\% in soccer.}

\section{Strategic Value and Diversity}
\label{sec:diversity}

We now examine the strategies that \sd{} generates from the same initial frame. We first ask whether these strategies create valuable scoring opportunities, according to the value model (\cref{sec:scoring_value}) and according to human experts (\cref{sec:human_preference}). We then ask whether they differ from each other (\cref{sec:strategic_diversity}). All analyses use the realistic continuations among the 16 continuations per scene that \sd{} generates with the outcome-directed prompt (Prompt~B).

\subsection{Value of the Best Continuation}
\label{sec:scoring_value}

We first examine whether generating more continuations leads to better scoring opportunities. For each scene, we select the continuation with the highest estimated value among $k$ of the 16 generated continuations. A continuation with an error receives a value of zero, so the value is zero if none of the $k$ continuations is realistic. We report this best-of-$k$ value, averaged over all subsets of $k$ continuations and over all 100 scenes, and compare it with the average value of the real plays.

\begin{figure}[t]
  \centering
  \includegraphics[width=\linewidth]{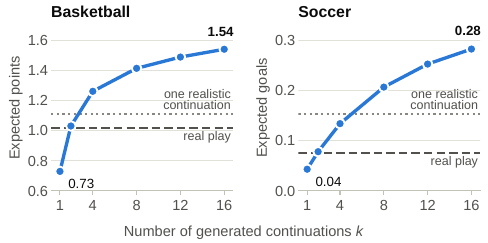}
  \vspace{-0.5cm}
    \caption{\textbf{Value of the best of $k$ continuations.} For each scene, we select the highest-valued continuation among $k$ of the 16 generated ones, where a continuation with an error counts as zero. Values are averaged over the 100 scenes. The dashed line shows the average value of the real plays, and the dotted line shows the average value of a single realistic continuation. We observe that the best of two already matches the real play and that the best of 16 exceeds it by 0.52 expected points and 0.21 expected goals.}
  \label{fig:best_of_k}
  \vspace{-0.4cm}
\end{figure}

\Cref{fig:best_of_k} shows the results. A single continuation is on average less valuable than the real play. In basketball, it reaches 0.73 expected points, and the real play reaches 1.02. In soccer, it reaches 0.04 expected goals, and the real play reaches 0.08. The reason is that 34\% of the basketball continuations and 73\% of the soccer continuations contain errors and receive a value of zero. With more continuations, the chance that at least one of them is realistic increases, and the best-of-$k$ value rises quickly. The best of two continuations already matches the real play in both sports. The best of 16 reaches 1.54 expected points in basketball and 0.28 expected goals in soccer, which exceeds the real plays by 0.52 expected points and 0.21 expected goals. The increase is therefore substantial in both sports, and the value has not saturated at $k=16$.

\subsection{Expert Preference Study}
\label{sec:human_preference}

The results above rely on the estimates of the value model. We therefore test whether human experts reach the same conclusion. For each scene, we take the three different strategies with the highest estimated value, or fewer if the scene has fewer, and sample one realistic continuation from them at random. We pair this continuation with the real play. The study tests whether experts prefer the continuations that the value model rates highest. Both plays start from the same initial frame and end at the moment of the shot, so the experts do not see the outcome. Two soccer scenes have no realistic continuation, which leaves 100 basketball scenes and 98 soccer scenes. Three domain experts view each pair in random order and choose the play that they would recommend to the team, or they state no preference.

\begin{figure}[t]
  \centering
  \includegraphics[width=\columnwidth]{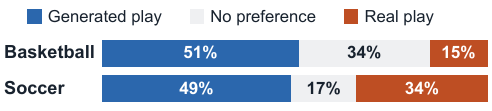}
  \caption{\textbf{Expert preferences for generated and real plays.} We compared each real play with one realistic continuation sampled at random from the scene’s top three strategies. Experts recommended the generated play in 51\% of basketball judgments and 49\% of soccer judgments, compared with 15\% and 34\% for the real play.}
  \label{fig:expert_preference}
  \vspace{-0.4cm}
\end{figure}

In basketball, the experts recommend the generated continuation in 51\% of the 300 judgments and the real play in 15\%, and they state no preference in 34\%. In soccer, they recommend the generated continuation in 49\% of the 294 judgments and the real play in 34\%, and they state no preference in 17\%. In both sports, the experts therefore recommend the generated continuation more often than the real play (Fig.~\ref{fig:expert_preference}). Independent human judgment thus confirms that the selected continuations improve on the real plays.

\suppressfloats[t]

\finding{2 (Value)}{The best of 16 continuations reaches 1.54 expected points in basketball and 0.28 expected goals in soccer, compared with 1.02 and 0.08 for the real plays. Human experts also recommend the selected continuations more often than the real plays.}

\subsection{Strategic Diversity}
\label{sec:strategic_diversity}

\begin{figure*}[t]
  \centering
  \includegraphics[width=0.97\linewidth]{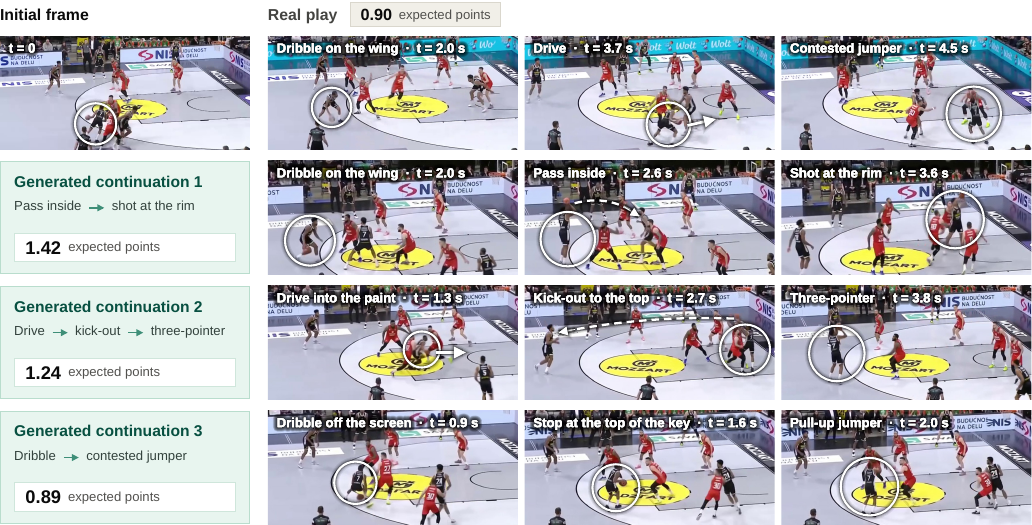}
  \caption{\textbf{Different strategies from the same initial frame.} We show the real play and three realistic continuations that \sd{} generates for one basketball scene. Each row shows three frames of one play, labeled with the time after the initial frame, and the labels on the left give the strategy and the value of each play. White circles mark the player with the ball, dashed arrows show passes, and solid arrows show player movement. We observe that the continuations follow different strategies and that two of them create a better scoring opportunity than the real play.}
  \label{fig:strategy_example}
  \vspace{-0.4cm}
\end{figure*}

We next examine whether the realistic continuations of a scene follow different strategies. As described in \cref{sec:criteria}, the experts describe the strategy of each continuation, and continuations of the same scene that follow the same strategy receive the same description. For example, the three continuations in \cref{fig:strategy_example} follow three different strategies. For each scene, we count the different strategies among the realistic continuations when $k$ of the 16 continuations are generated. As before, we average this number over all subsets of $k$ continuations and over all 100 scenes.

With all 16 continuations, the 10.6 realistic continuations of a basketball scene follow on average 6.4 different strategies, and the 4.3 realistic continuations of a soccer scene follow 2.9. Some continuations therefore repeat a strategy, but the number of different strategies has not saturated. Doubling the number of continuations from 8 to 16 increases the number of different strategies from 4.0 to 6.4 in basketball and from 1.7 to 2.9 in soccer. Additional continuations are therefore likely to yield further strategies.

Many of these strategies are also valuable. We consider a generated strategy better than the real play if at least one of its realistic continuations matches or exceeds the value of the real play. On average, the generator finds 4.3 better strategies per scene in basketball and 2.2 in soccer. It finds at least two better strategies in 91\% of the basketball scenes and 72\% of the soccer scenes. It finds at least three better strategies in 79\% of the basketball scenes and 39\% of the soccer scenes. The numbers are lower in soccer, where fewer continuations are realistic. For most scenes, the generator therefore finds more than one strategy that improves on the real play.

\finding{3 (Diversity)}{Repeated sampling from the same initial frame yields diverse strategies. The realistic continuations of a scene follow on average 6.4 different strategies in basketball and 2.9 in soccer. In most scenes, more than one of these strategies improves on the real play.}

\section{Explaining the Value Gains}
\label{sec:improvement}

\Cref{sec:diversity} shows that the best of several continuations is more valuable than the real play. In this section, we examine the effect of the outcome-directed prompt on this gain and test whether the best-of-$k$ selection inflates it.

\paragraph{Effect of the outcome-directed prompt.}
The outcome-directed prompt (Prompt~B) asks the model for the best possible scoring opportunity, so the prompt alone could explain the gain. To test this explanation, we compare one continuation generated with this prompt with one generated with the neutral prompt (Prompt~A) for every scene. In the scenes in which both continuations end in a shot, the outcome-directed prompt increases the average value by 0.02 expected points in basketball, which is not statistically significant ($p=0.76$). In soccer, the average values with the two prompts differ by less than 0.01 expected goals. The prompt therefore does not make the scoring opportunities more valuable, and the gain comes from the selection among several continuations (\cref{fig:best_of_k}). The full prompt comparison is provided in the supplementary material.

\paragraph{Control for inflated best-of-$k$ values.}
The best-of-$k$ selection could inflate the value, since it picks the most favorable of several continuations. To test this, we let the generator re-simulate the real play and apply the same selection. For 40 scenes per sport, we prompt the generator with a description of the real play (Prompt~C). Domain experts check every continuation, and we use only the continuations that are realistic and reproduce the described play. Since these re-simulations follow the strategy of the real play, a single re-simulation should be as valuable as the real play on average, and any gain of the best re-simulation over the real play is inflation.

In basketball, a single re-simulation reaches 1.00 expected points on average, the same value as the real play. With about three re-simulations per scene, the best one exceeds the real play by only 0.09 expected points. In comparison, the best of four outcome-directed continuations exceeds the real play by 0.24 expected points, and the best of 16 exceeds it by 0.52 (\cref{fig:best_of_k}). Inflation therefore accounts for less than half of the basketball gain with four continuations, a number comparable to the three re-simulations. In soccer, a single re-simulation reaches 0.12 expected goals on average, 0.06 more than the real plays of these scenes ($p=0.018$). Generated soccer plays are therefore valued higher than real plays with the same strategy, and part of the soccer gain of 0.21 expected goals is inflation. The soccer control has fewer than two re-simulations per scene, which is too few to measure the inflation of a selection among 16 continuations. Details of this control are provided in the supplementary material.

\finding{4 (Source of Gains)}{Outcome-directed prompting alone yields no significant improvement. In basketball, best-of-$k$ inflation accounts for less than half of the gain with four continuations (0.09 of 0.24 expected points). In soccer, a single re-simulated play is already valued 0.06 expected goals above the real play, so part of the gain is inflation.}

\section{Discussion and Conclusion}
\label{sec:conclusion}

We studied whether pretrained video generators can serve as zero-shot simulators of strategic behavior. Our results show that realism is the main limitation of current generators, since most models fail to produce coherent multi-agent plays and even the strongest model makes physical or behavioral errors in many of its continuations. However, the continuations that domain experts judge to be realistic follow diverse strategies, and the best of them create better scoring opportunities than the real plays, which an expert preference study confirms.

\paragraph{Limitations and future work.}
First, the value-based selection is meaningful only after the screening. Without the screening, the selection can favor continuations with errors, since a passive or missing defender creates an easy scoring opportunity. Our screening relies on domain experts and therefore does not scale, so automatic judges of multi-agent realism are an important next step. Second, the values of generated plays need further validation. Our control with re-simulated real plays indicates that generated soccer plays are valued higher than real plays with the same strategy, and we do not test whether the selected plays would succeed in real games. Third, our pipeline only samples continuations and selects among them. Guiding the generation toward valuable strategies, for example, through value-aware sampling or explicit descriptions of a strategy, could find better plays with fewer continuations.

\section*{LLM Usage Statement}
We do not use language models to produce any label, value, or result reported in this paper. All realism ratings, strategy descriptions, and error annotations are made by human experts. The expected values are computed by learned value models, and the motion statistics are computed from player tracks; neither involves a language model. The video generators that we evaluate are the subject of the study and are described in the main text.

We use Claude and GPT to assist with manuscript revision, with code for data processing, statistical analysis, and plots, and with the layout of figures. The authors designed all experiments and verified all numbers and claims.

\section*{Acknowledgements}
\label{sec:acknowledgements}
This work was supported by the Laboratory for Analytic Sciences via NC State University, ONR Award N00014-23-1-2356, the Sony Focused Research Award, NSF CAREER Award 2541848, and the Home Team Science and Technology Agency (HTX), Singapore, through a research collaboration with ST Engineering.

{
    \small
    \bibliographystyle{ieeenat_fullname}
    \bibliography{main,supp}

@article{gao2025seedance,
  title={Seedance 1.0: Exploring the boundaries of video generation models},
  author={Gao, Yu and Guo, Haoyuan and Hoang, Tuyen and Huang, Weilin and Jiang, Lu and Kong, Fangyuan and Li, Huixia and Li, Jiashi and Li, Liang and Li, Xiaojie and others},
  journal={arXiv preprint arXiv:2506.09113},
  year={2025}
}

@article{bytedance2026seedance2,
  title={Seedance 2.0: Advancing video generation for world complexity},
  author={Seedance, Team and Chen, De and Chen, Liyang and Chen, Xin and Chen, Ying and Chen, Zhuo and Chen, Zhuowei and Cheng, Feng and Cheng, Tianheng and Cheng, Yufeng and others},
  journal={arXiv preprint arXiv:2604.14148},
  year={2026}
}

@article{wan2025,
  title={Wan: Open and advanced large-scale video generative models},
  author={Wan, Team and Wang, Ang and Ai, Baole and Wen, Bin and Mao, Chaojie and Xie, Chen-Wei and Chen, Di and Yu, Feiwu and Zhao, Haiming and Yang, Jianxiao and others},
  journal={arXiv preprint arXiv:2503.20314},
  year={2025}
}

@article{kong2024hunyuanvideo,
  title={Hunyuanvideo: A systematic framework for large video generative models},
  author={Kong, Weijie and Tian, Qi and Zhang, Zijian and Min, Rox and Dai, Zuozhuo and Zhou, Jin and Xiong, Jiangfeng and Li, Xin and Wu, Bo and Zhang, Jianwei and others},
  journal={arXiv preprint arXiv:2412.03603},
  year={2024}
}

@article{tencent2025hunyuan15,
  title={Hunyuanvideo 1.5 technical report},
  author={Wu, Bing and Zou, Chang and Li, Changlin and Huang, Duojun and Yang, Fang and Tan, Hao and Peng, Jack and Wu, Jianbing and Xiong, Jiangfeng and Jiang, Jie and others},
  journal={arXiv preprint arXiv:2511.18870},
  year={2025}
}

@article{hacohen2024ltx,
  title={Ltx-video: Realtime video latent diffusion},
  author={HaCohen, Yoav and Chiprut, Nisan and Brazowski, Benny and Shalem, Daniel and Moshe, Dudu and Richardson, Eitan and Levin, Eran and Shiran, Guy and Zabari, Nir and Gordon, Ori and others},
  journal={arXiv preprint arXiv:2501.00103},
  year={2024}
}

@article{lightricks2026ltx2,
  title={Ltx-2: Efficient joint audio-visual foundation model},
  author={HaCohen, Yoav and Brazowski, Benny and Chiprut, Nisan and Bitterman, Yaki and Kvochko, Andrew and Berkowitz, Avishai and Shalem, Daniel and Lifschitz, Daphna and Moshe, Dudu and Porat, Eitan and others},
  journal={arXiv preprint arXiv:2601.03233},
  year={2026}
}

@misc{minimax2026h3,
  title={{MiniMax H3}},
  author={{MiniMax}},
  year={2026},
  howpublished={Model card, \url{https://huggingface.co/MiniMaxAI/MiniMax-H3}}
}

@misc{xai2026grok,
  title={{Grok Imagine Video 1.5}},
  author={{xAI}},
  year={2026},
  howpublished={Model release, \url{https://x.ai/news/grok-imagine-video-1-5}}
}

@misc{brooks2024sora,
  title={Video generation models as world simulators},
  author={Brooks, Tim and Peebles, Bill and Holmes, Connor and DePue, Will and Guo, Yufei and Jing, Li and Schnurr, David and Taylor, Joe and Luhman, Troy and Luhman, Eric and Ng, Clarence and Wang, Ricky and Ramesh, Aditya},
  year={2024},
  howpublished={OpenAI technical report, \url{https://openai.com/index/video-generation-models-as-world-simulators/}}
}

@inproceedings{bruce2024genie,
  title={Genie: Generative interactive environments},
  author={Bruce, Jake and Dennis, Michael D and Edwards, Ashley and Parker-Holder, Jack and Shi, Yuge and Hughes, Edward and Lai, Matthew and Mavalankar, Aditi and Steigerwald, Richie and Apps, Chris and others},
  booktitle={Forty-first international conference on machine learning},
  year={2024}
}

@article{nvidia2025cosmos,
  title={Cosmos world foundation model platform for physical ai},
  author={Agarwal, Niket and Ali, Arslan and Bala, Maciej and Balaji, Yogesh and Barker, Erik and Cai, Tiffany and Chattopadhyay, Prithvijit and Chen, Yongxin and Cui, Yin and Ding, Yifan and others},
  journal={arXiv preprint arXiv:2501.03575},
  year={2025}
}

@inproceedings{huang2024vbench,
  title={Vbench: Comprehensive benchmark suite for video generative models},
  author={Huang, Ziqi and He, Yinan and Yu, Jiashuo and Zhang, Fan and Si, Chenyang and Jiang, Yuming and Zhang, Yuanhan and Wu, Tianxing and Jin, Qingyang and Chanpaisit, Nattapol and others},
  booktitle={2024 IEEE/CVF Conference on Computer Vision and Pattern Recognition (CVPR)},
  pages={21807--21818},
  year={2024},
  organization={IEEE}
}

@article{zheng2025vbench2,
  title={Vbench-2.0: Advancing video generation benchmark suite for intrinsic faithfulness},
  author={Zheng, Dian and Huang, Ziqi and Liu, Hongbo and Zou, Kai and He, Yinan and Zhang, Fan and Gu, Lulu and Zhang, Yuanhan and He, Jingwen and Zheng, Wei-Shi and others},
  journal={arXiv preprint arXiv:2503.21755},
  year={2025}
}

@inproceedings{liu2024evalcrafter,
  title={Evalcrafter: Benchmarking and evaluating large video generation models},
  author={Liu, Yaofang and Cun, Xiaodong and Liu, Xuebo and Wang, Xintao and Zhang, Yong and Chen, Haoxin and Liu, Yang and Zeng, Tieyong and Chan, Raymond and Shan, Ying},
  booktitle={2024 IEEE/CVF Conference on Computer Vision and Pattern Recognition (CVPR)},
  pages={22139--22149},
  year={2024},
  organization={IEEE}
}

@inproceedings{motamed2025physicsiq,
  title={Do generative video models understand physical principles?},
  author={Motamed, Saman and Culp, Laura and Swersky, Kevin and Jaini, Priyank and Geirhos, Robert},
  booktitle={2026 IEEE/CVF Winter Conference on Applications of Computer Vision (WACV)},
  pages={948--958},
  year={2026},
  organization={IEEE}
}

@inproceedings{bansal2024videophy,
  title={Videophy: Evaluating physical commonsense for video generation},
  author={Bansal, Hritik and Lin, Zongyu and Xie, Tianyi and Zong, Zeshun and Yarom, Michal and Bitton, Yonatan and Jiang, Chenfanfu and Sun, Yizhou and Chang, Kai-Wei and Grover, Aditya},
  booktitle={International Conference on Learning Representations},
  volume={2025},
  pages={102075--102121},
  year={2025}
}

@article{kang2024farworld,
  title={How far is video generation from world model: A physical law perspective},
  author={Kang, Bingyi and Yue, Yang and Lu, Rui and Lin, Zhijie and Zhao, Yang and Wang, Kaixin and Huang, Gao and Feng, Jiashi},
  journal={arXiv preprint arXiv:2411.02385},
  year={2024}
}

@article{lucey2015quality,
  title={quality vs quantity: Improved shot prediction in soccer using strategic features from spatiotemporal data},
  author={Lucey, Patrick and Bialkowski, Alina and Monfort, Mathew and Carr, Peter and Matthews, Iain},
  year={2015},
  publisher={MIT}
}

@article{anzer2021goal,
  title={A goal scoring probability model for shots based on synchronized positional and event data in football (soccer)},
  author={Anzer, Gabriel and Bauer, Pascal},
  journal={Frontiers in sports and active living},
  volume={3},
  pages={624475},
  year={2021},
  publisher={Frontiers Media SA}
}

@article{cervone2016multiresolution,
  title={A multiresolution stochastic process model for predicting basketball possession outcomes},
  author={Cervone, Daniel and D’Amour, Alex and Bornn, Luke and Goldsberry, Kirk},
  journal={Journal of the American Statistical Association},
  volume={111},
  number={514},
  pages={585--599},
  year={2016},
  publisher={Taylor \& Francis}
}

@article{fernandez2021framework,
  title={A framework for the fine-grained evaluation of the instantaneous expected value of soccer possessions},
  author={Fern{\'a}ndez, Javier and Bornn, Luke and Cervone, Daniel},
  journal={Machine Learning},
  volume={110},
  number={6},
  pages={1389--1427},
  year={2021},
  publisher={Springer}
}

@inproceedings{decroos2019vaep,
  title={Actions speak louder than goals: Valuing player actions in soccer},
  author={Decroos, Tom and Bransen, Lotte and Van Haaren, Jan and Davis, Jesse},
  booktitle={Proceedings of the 25th ACM SIGKDD international conference on knowledge discovery \& data mining},
  pages={1851--1861},
  year={2019}
}

@inproceedings{le2017ghosting,
  title={Data-Driven Ghosting using Deep Imitation Learning},
  author={Le, Hoang M. and Carr, Peter and Yue, Yisong and Lucey, Patrick},
  booktitle={MIT Sloan Sports Analytics Conference},
  year={2017},
  url={https://studios.disneyresearch.com/2017/03/03/data-driven-ghosting-using-deep-imitation-learning/}
}

@inproceedings{le2017coordinated,
  title={Coordinated multi-agent imitation learning},
  author={Le, Hoang M and Yue, Yisong and Carr, Peter and Lucey, Patrick},
  booktitle={International conference on machine learning},
  pages={1995--2003},
  year={2017},
  organization={PMLR}
}

@inproceedings{felsen2018where,
  title={Where will they go? predicting fine-grained adversarial multi-agent motion using conditional variational autoencoders},
  author={Felsen, Panna and Lucey, Patrick and Ganguly, Sujoy},
  booktitle={European Conference on Computer Vision},
  pages={761--776},
  year={2018},
  organization={Springer}
}

@article{brown2024monkeys,
  title={Large language monkeys: Scaling inference compute with repeated sampling},
  author={Brown, Bradley and Juravsky, Jordan and Ehrlich, Ryan and Clark, Ronald and Le, Quoc V and R{\'e}, Christopher and Mirhoseini, Azalia},
  journal={arXiv preprint arXiv:2407.21787},
  year={2024}
}

@inproceedings{ma2025inferencetime,
  title={Scaling inference time compute for diffusion models},
  author={Ma, Nanye and Tong, Shangyuan and Jia, Haolin and Hu, Hexiang and Su, Yu-Chuan and Zhang, Mingda and Yang, Xuan and Li, Yandong and Jaakkola, Tommi and Jia, Xuhui and others},
  booktitle={2025 IEEE/CVF Conference on Computer Vision and Pattern Recognition (CVPR)},
  pages={2523--2534},
  year={2025},
  organization={IEEE}
}

@inproceedings{liu2025videot1,
  title={Video-t1: Test-time scaling for video generation},
  author={Liu, Fangfu and Wang, Hanyang and Cai, Yimo and Zhang, Kaiyan and Zhan, Xiaohang and Duan, Yueqi},
  booktitle={2025 IEEE/CVF International Conference on Computer Vision (ICCV)},
  pages={18671--18681},
  year={2025},
  organization={IEEE}
}

@inproceedings{sun2024t2vcompbench,
  title={T2v-compbench: A comprehensive benchmark for compositional text-to-video generation},
  author={Sun, Kaiyue and Huang, Kaiyi and Liu, Xian and Wu, Yue and Xu, Zihan and Li, Zhenguo and Liu, Xihui},
  booktitle={2025 IEEE/CVF Conference on Computer Vision and Pattern Recognition (CVPR)},
  pages={8406--8416},
  year={2025},
  organization={IEEE}
}

@inproceedings{giancola2018soccernet,
  author = {Giancola, Silvio and Amine, Mohieddine and Dghaily, Tarek and Ghanem, Bernard},
  title = {SoccerNet: A Scalable Dataset for Action Spotting in Soccer Videos},
  booktitle = {The IEEE Conference on Computer Vision and Pattern Recognition (CVPR) Workshops},
  month = {June},
  year = {2018}
}

@inproceedings{deliege2021soccernetv2,
  title={Soccernet-v2: A dataset and benchmarks for holistic understanding of broadcast soccer videos},
  author={Deliege, Adrien and Cioppa, Anthony and Giancola, Silvio and Seikavandi, Meisam J and Dueholm, Jacob V and Nasrollahi, Kamal and Ghanem, Bernard and Moeslund, Thomas B and Van Droogenbroeck, Marc},
  booktitle={2021 IEEE/CVF Conference on Computer Vision and Pattern Recognition Workshops (CVPRW)},
  pages={4508--4519},
  year={2021},
  organization={IEEE}
}

@inproceedings{xarles2024tdeed,
  title={T-deed: Temporal-discriminability enhancer encoder-decoder for precise event spotting in sports videos},
  author={Xarles, Artur and Escalera, Sergio and Moeslund, Thomas B and Clap{\'e}s, Albert},
  booktitle={2024 IEEE/CVF Conference on Computer Vision and Pattern Recognition Workshops (CVPRW)},
  pages={3410--3419},
  year={2024},
  organization={IEEE}
}

@inproceedings{pan2025basket,
  title={Basket: A large-scale video dataset for fine-grained skill estimation},
  author={Pan, Yulu and Zhang, Ce and Bertasius, Gedas},
  booktitle={2025 IEEE/CVF Conference on Computer Vision and Pattern Recognition (CVPR)},
  pages={28952--28962},
  year={2025},
  organization={IEEE}
}

@inproceedings{pan2026svi,
  title={SVI-Bench: A Dynamic Microworld for Strategic Video Intelligence},
  author={Pan, Yulu and Yi, Han and Ha, Seongsu and Islam, Md Mohaiminul and Zhang, Benjamin and Torresani, Lorenzo and Bertasius, Gedas},
  booktitle={European Conference on Computer Vision},
  pages={202--223},
  year={2026},
  organization={Springer}
}

@misc{chatterjee2025cinemetrics,
      title={Stable Cinemetrics : Structured Taxonomy and Evaluation for Professional Video Generation}, 
      author={Agneet Chatterjee and Rahim Entezari and Maksym Zhuravinskyi and Maksim Lapin and Reshinth Adithyan and Amit Raj and Chitta Baral and Yezhou Yang and Varun Jampani},
      year={2025},
      eprint={2509.26555},
      archivePrefix={arXiv},
      primaryClass={cs.CV},
      url={https://arxiv.org/abs/2509.26555}, 
}

@inproceedings{li2024genaibench,
  title={Evaluating and improving compositional text-to-visual generation},
  author={Li, Baiqi and Lin, Zhiqiu and Pathak, Deepak and Li, Jiayao and Fei, Yixin and Wu, Kewen and Xia, Xide and Zhang, Pengchuan and Neubig, Graham and Ramanan, Deva},
  booktitle={2024 IEEE/CVF Conference on Computer Vision and Pattern Recognition Workshops (CVPRW)},
  pages={5290--5301},
  year={2024},
  organization={IEEE}
}

@article{yuan2026wmreward,
  title={Inference-time physics alignment of video generative models with latent world models},
  author={Yuan, Jianhao and Zhang, Xiaofeng and Friedrich, Felix and Beltran-Velez, Nicolas and Hall, Melissa and Askari-Hemmat, Reyhane and Han, Xiaochuang and Ballas, Nicolas and Drozdzal, Michal and Romero-Soriano, Adriana},
  journal={arXiv preprint arXiv:2601.10553},
  year={2026}
}

@article{simeoni2025dinov3,
  title={Dinov3},
  author={Sim{\'e}oni, Oriane and Vo, Huy V and Seitzer, Maximilian and Baldassarre, Federico and Oquab, Maxime and Jose, Cijo and Khalidov, Vasil and Szafraniec, Marc and Yi, Seungeun and Ramamonjisoa, Micha{\"e}l and others},
  journal={arXiv preprint arXiv:2508.10104},
  year={2025}
}

@misc{wyscout,
  title        = {Wyscout},
  author       = {{Hudl}},
  howpublished = {\url{https://www.hudl.com/products/wyscout}},
  note         = {Accessed 2026}
}

@misc{sportvu,
  author       = {{linouk23}},
  title        = {{NBA Player Movements}},
  howpublished = {\url{https://github.com/linouk23/NBA-Player-Movements}},
  note         = {SportVU data logs and visualization code. Accessed in 2026}
}

@article{rao2026gentac,
  title={GenTac: Generative Modeling and Forecasting of Soccer Tactics},
  author={Rao, Jiayuan and Gui, Tianlin and Wu, Haoning and Wang, Yanfeng and Xie, Weidi},
  journal={arXiv preprint arXiv:2604.11786},
  year={2026}
}

@article{hodges1958significance,
  title={The significance probability of the Smirnov two-sample test},
  author={Hodges Jr, JL},
  journal={Arkiv f{\"o}r matematik},
  volume={3},
  number={5},
  pages={469--486},
  year={1958},
  publisher={Kluwer Academic Publishers, Dordrecht}
}

@misc{bytedance2026seedance25,
  title={One-take Creation, Flexible Referencing: Introducing {Seedance 2.5}},
  author={{ByteDance Seed}},
  year={2026},
  howpublished={Model release, \url{https://seed.bytedance.com/en/blog/one-take-creation-flexible-referencing-introducing-seedance-2-5}}
}

@misc{alibaba2026wan3,
  title={{Wan3.0} Video Generation},
  author={{Alibaba Cloud}},
  year={2026},
  howpublished={Model documentation, \url{https://www.alibabacloud.com/help/en/model-studio/wan3-video-generation-guide}}
}

@misc{fal2026h3max,
  title={Introducing {H3 Max} by fal},
  author={{Team fal}},
  year={2026},
  howpublished={Model release, \url{https://blog.fal.ai/introducing-h3-max-by-fal/}}
}

@article{du2023unipi,
  title={Learning universal policies via text-guided video generation},
  author={Du, Yilun and Yang, Sherry and Dai, Bo and Dai, Hanjun and Nachum, Ofir and Tenenbaum, Josh and Schuurmans, Dale and Abbeel, Pieter},
  journal={Advances in neural information processing systems},
  volume={36},
  pages={9156--9172},
  year={2023}
}

@article{ge2021yolox,
  title={Yolox: Exceeding yolo series in 2021},
  author={Ge, Zheng and Liu, Songtao and Wang, Feng and Li, Zeming and Sun, Jian},
  journal={arXiv preprint arXiv:2107.08430},
  year={2021}
}

@inproceedings{cui2023sportsmot,
  title={Sportsmot: A large multi-object tracking dataset in multiple sports scenes},
  author={Cui, Yutao and Zeng, Chenkai and Zhao, Xiaoyu and Yang, Yichun and Wu, Gangshan and Wang, Limin},
  booktitle={2023 IEEE/CVF International Conference on Computer Vision (ICCV)},
  pages={9887--9897},
  year={2023},
  organization={IEEE}
}

@inproceedings{stanczyk2025no,
  title={No train yet gain: Towards generic multi-object tracking in sports and beyond},
  author={Stanczyk, Tomasz and Yoon, Seongro and Bremond, Francois},
  booktitle={2025 IEEE/CVF Conference on Computer Vision and Pattern Recognition Workshops (CVPRW)},
  pages={6029--6038},
  year={2025},
  organization={IEEE}
}

@article{tschannen2025siglip2,
  title={Siglip 2: Multilingual vision-language encoders with improved semantic understanding, localization, and dense features},
  author={Tschannen, Michael and Gritsenko, Alexey and Wang, Xiao and Naeem, Muhammad Ferjad and Alabdulmohsin, Ibrahim and Parthasarathy, Nikhil and Evans, Talfan and Beyer, Lucas and Xia, Ye and Mustafa, Basil and others},
  journal={arXiv preprint arXiv:2502.14786},
  year={2025}
}

@inproceedings{zhou2019omni,
  title={Omni-scale feature learning for person re-identification},
  author={Zhou, Kaiyang and Yang, Yongxin and Cavallaro, Andrea and Xiang, Tao},
  booktitle={2019 IEEE/CVF International Conference on Computer Vision (ICCV)},
  pages={3701--3711},
  year={2019},
  organization={IEEE}
}

@inproceedings{gutierrez2024no,
  title={No bells, just whistles: Sports field registration by leveraging geometric properties},
  author={Guti{\'e}rrez-P{\'e}rez, Marc and Agudo, Antonio},
  booktitle={2024 IEEE/CVF Conference on Computer Vision and Pattern Recognition Workshops (CVPRW)},
  pages={3325--3334},
  year={2024},
  organization={IEEE}
}

@inproceedings{sun2019deep,
  title={Deep high-resolution representation learning for human pose estimation},
  author={Sun, Ke and Xiao, Bin and Liu, Dong and Wang, Jingdong},
  booktitle={2019 IEEE/CVF conference on computer vision and pattern recognition (CVPR)},
  pages={5686--5696},
  year={2019},
  organization={IEEE}
}
}
\clearpage
\maketitlesupplementary
\appendix

This supplementary material is organized as follows. \cref{sec:app_data} describes the evaluation data, \cref{sec:app_implementation} gives the implementation of video generation and value estimation, \cref{sec:app_expert_annotation} describes the expert annotation, and \cref{sec:app_metrics} defines the evaluation metrics. \cref{sec:app_comparison} provides additional results of the model comparison. \cref{sec:app_realism_study,sec:app_shot_pairs,sec:app_preference} report the three human studies. \cref{sec:app_prompts,sec:app_control} present the two analyses of Sec.~6 of the main paper.

\section{Evaluation Data}
\label{sec:app_data}

Our study uses 200 scenes, 100 per sport. This section describes the sources of these scenes (\cref{sec:app_scenes}) and the annotation of the initial frame and the shot-release frame of each real play (\cref{sec:app_frames}).

\subsection{Basketball and Soccer Scenes}
\label{sec:app_scenes}

Each scene comes from the broadcast of a real game. Here we list the leagues, the games, and the clip format for each sport.

\paragraph{Basketball.}
The 100 basketball scenes come from 89 games across five leagues during the 2023--24 season: Liga Endesa (28 scenes), ABA League (21), NBL (20), VTB United League (16), and NCAA Division~I (15). The broadcast clips have a resolution of $1280{\times}720$ at 30 frames per second. Play-by-play logs provide the shot type and location. None of these games is used to train the basketball value model (\cref{sec:app_value}).

\paragraph{Soccer.}
The 100 soccer scenes come from 40 games in the English Premier League (45 scenes) and Spanish La Liga (55 scenes). Of these, 81 scenes come from 33 games spanning the 2021--22 to 2024--25 seasons in SVI-Bench~\cite{pan2026svi}, and 19 scenes come from seven games in the 2015--16 and 2016--17 seasons in SoccerNet~\cite{giancola2018soccernet}. The broadcast clips have a resolution of $1280{\times}720$ at 25 frames per second. Similar to basketball, none of these games is used to train the soccer value model (\cref{sec:app_value}).

\subsection{Initial and Shot-Release Frames}
\label{sec:app_frames}

For each sport, a domain expert manually selects the initial frame that minimizes player occlusion and ensures that the player in possession of the ball is clearly identifiable. The shot detector (\cref{sec:app_shot_detection}) then locates the shot-release frame, which the expert verifies and adjusts as needed to capture the moment the ball leaves the shooter's hand in basketball or is struck in soccer. A second annotator independently checks both frame annotations for every scene.

\section{Implementation Details}
\label{sec:app_implementation}

This section provides the implementation details of video generation and value estimation. We first list all of the video generators used (\cref{sec:app_models}), the prompts (\cref{sec:app_generation}), and the number of continuations that we generate (\cref{sec:app_num_continuations}). We then describe how we locate the shot release in a continuation (\cref{sec:app_shot_detection}) and how the value models estimate the value of the shot (\cref{sec:app_value}).

\subsection{Video Generators}
\label{sec:app_models}

\Cref{tab:app_models} lists the nine image-to-video models that we compare. We access the five closed models through the APIs of their providers and run the four open models locally from the released weights. All models run with their default sampling settings, generate about five seconds of video, and receive the same initial frame and the same prompt. The models differ in output resolution and frame rate, which we keep as generated.

\begin{table}[t]
  \centering\small
  \caption{\textbf{Output format of the nine image-to-video models.} All models generate about five seconds of video from the initial frame.}
  \label{tab:app_models}
  \setlength{\tabcolsep}{4pt}
  \resizebox{\linewidth}{!}{%
\begin{tabular}{@{}llccc@{}}
    \toprule
    Model & Access & Resolution & Frame rate & Frames \\
    \midrule
    \sd{}                    & API  & $864{\times}496$ & 24 & 121 \\
    Seedance~2.5             & API  & $854{\times}480$ & 24 & 121 \\
    MiniMax~H3~Max           & API  & $832{\times}480$ & 24 & 124 \\
    Wan~3.0                  & API  & $854{\times}480$ & 30 & 150 \\
    Grok Imagine Video~1.5   & API  & $736{\times}400$ & 24 & 121 \\
    \midrule
    Wan~2.2                  & Open & $832{\times}464$ & 16 & 81 \\
    HunyuanVideo~1.5         & Open & $848{\times}480$ & 24 & 121 \\
    LTX-2~19B                & Open & $832{\times}480$ & 24 & 121 \\
    MiniMax-H3~Base          & Open & $832{\times}480$ & 24 & 124 \\
    \bottomrule
  \end{tabular}%
}
\end{table}

\subsection{Prompts}
\label{sec:app_generation}
\label{sec:app_captions}

We use three prompts for the study. In this subsection, we give the exact text of Prompt~A and Prompt~B and describe how we construct Prompt~C.

\paragraph{Prompt A and Prompt B.}
The neutral prompt (Prompt~A) is \emph{``Continue this basketball play.''} for basketball and \emph{``Continue this soccer play.''} for soccer. The outcome-directed prompt (Prompt~B) is \emph{``Continue this basketball play into the best possible scoring opportunity.''}, with ``soccer'' in place of ``basketball'' for soccer.

\paragraph{Prompt C.}
Prompt~C appends a description of the real play to Prompt~B. For each scene, we construct a detailed description that specifies the action sequence leading to the shot, including passes, crosses, dribbles, and off-ball movements, as well as the shooter, shot location, and fine-grained shot type. Players are identified by their roles (e.g., ``the ball carrier'' or ``a teammate''), and the shot outcome is omitted. We refine the descriptions using a large language model to improve linguistic diversity and naturalness. A domain expert then verifies each description to ensure that the tactical details and action sequence are accurate and complete.

\subsection{Number of Continuations}
\label{sec:app_num_continuations}

With Prompt~A, we generate one continuation per model and scene, which gives $9 \times 200 = 1{,}800$ continuations. With Prompt~B, we generate 16 continuations per scene with \sd{}, which gives $16 \times 200 = 3{,}200$. With Prompt~C, we generate four continuations per scene with \sd{} and four more for 40 scenes per sport, which gives $4 \times 200 + 4 \times 80 = 1{,}120$. In total, we generate 6{,}120 continuations.

\subsection{Shot Detection}
\label{sec:app_shot_detection}
To estimate the value of a play, we first need to locate the shot release in each video with a shot detection model.
We use T-DEED~\cite{xarles2024tdeed} to locate shot release for both sports. For soccer, we use the official checkpoint trained on SoccerNet~\cite{deliege2021soccernetv2}, processing videos at their native frame rate with frames resized to $796{\times}448$. When multiple shots are detected, we retain the last event.

For basketball, we train the same architecture on 20{,}944 clips, evenly split between clips with and without a shot. Each input consists of 75 frames sampled at 15 frames per second and resized to $796{\times}448$. The detector achieves an F1 score of 0.97 on held-out basketball games. 

For both sports, an annotator manually verifies every detected shot in the \sd{} continuations and corrects its release time where necessary.

\subsection{Value Models}
\label{sec:app_value}

To estimate the scoring value of a shot from the video frames up to its release, we train one value model per sport. The basketball model predicts the expected points of the shot, and the soccer model predicts its expected goals, the probability that the shot results in a goal. This subsection describes the architecture and the training of each model.

\paragraph{Basketball Value Model.}
The basketball model predicts the probability of making a shot and its point value (2 or 3 points), whose product gives the estimated scoring value. Because a single make or miss does not directly measure opportunity quality, we supervise the video model with probability estimates from a teacher trained on SportVU tracking data~\cite{sportvu}.

\emph{Teacher.}
The teacher is trained on the observed outcomes of 84{,}554 shots from 613 NBA games in the 2015--16 season. It combines gradient-boosted trees over shot-context features with a small network that processes player trajectories preceding release. The context features describe shot geometry (distance, angle, and point value), defensive pressure (nearest-defender distance and defender counts within 4 and 6 feet), player movement (shooter and closing-defender speeds), and possession context (time since receiving the ball, dribble count, and shot clock). Shooter identity is not included as an input.

We generate supervision targets through 10-fold cross-validation grouped by game, ensuring that each shot receives a prediction from a teacher trained without its game. These out-of-fold predictions have an expected calibration error of 0.007.

\emph{Video model.}
The video model uses a DINOv3 ViT-H/16+ backbone~\cite{simeoni2025dinov3} to encode four frames at 0.6, 0.4, 0.2, and 0 seconds before release, each resized to $672{\times}384$. Lightweight transformers aggregate the frame features over time, and separate output heads predict the make probability and point value. Additional heads predict 14 auxiliary quantities derived from tracking data, including shot distance and nearest-defender distance, to provide further supervision during training.

We use broadcast clips corresponding to the teacher's shots, with each clip assigned its out-of-fold teacher prediction. After excluding clips containing camera cuts or zooms, we retain 50{,}212 clips, split by game into 40{,}686 training and 9{,}526 validation clips. Training matches the predicted make probabilities to the teacher's estimates, with additional supervision from shot outcomes, point values, and auxiliary quantities. On the validation set, predicted make probabilities achieve a Pearson correlation of $r=0.765$ with the teacher's estimates.

\paragraph{Soccer Value Model.}
For soccer, we directly supervise the video model with expected-goals labels provided by Wyscout~\cite{wyscout}. The dataset contains 24{,}380 broadcast shot clips from 1{,}136 games, each ending at shot release. Splitting by game yields 19{,}166 training and 5{,}214 validation clips.

The model uses a DINOv3 ViT-H/16+ backbone to encode four frames spanning the final 0.6 seconds through release, each resized to $1024{\times}576$. Training matches the predicted expected goals to the Wyscout labels, with shot outcomes, distance, and angle to the goal as auxiliary targets. On the validation set, predictions achieve a Pearson correlation of $r=0.755$ with the Wyscout labels.

\section{Expert Annotation}
\label{sec:app_expert_annotation}

We rely on expert annotation to evaluate the generated continuations. In this section, we describe the three annotations that one domain expert per sport provides for every \sd{} continuation generated with Prompt~B: the realism screening (\cref{sec:app_screening}), the error types (\cref{sec:app_errors}), and the strategy descriptions (\cref{sec:app_strategy}).

\subsection{Realism Screening}
\label{sec:app_screening}

One domain expert per sport reviews all \sd{} continuations generated with Prompt~B. Each continuation is first assessed for coherence: whether it depicts an interpretable sequence of actions that permits strategy analysis. The expert then records all observed errors, including physical inconsistencies, such as players appearing or disappearing and implausible ball or player motion, and behavioral errors, such as unrealistically passive defense and rule violations. A continuation is classified as \emph{realistic} only if it depicts a coherent play and contains no annotated errors. This criterion retains 1{,}055 of the 1{,}600 basketball continuations (66\%) and 425 of the 1{,}600 soccer continuations (27\%).

\subsection{Error Taxonomy}
\label{sec:app_errors}

\begin{figure*}[p]
  \centering
  \includegraphics[width=\textwidth,height=0.9\textheight,keepaspectratio]{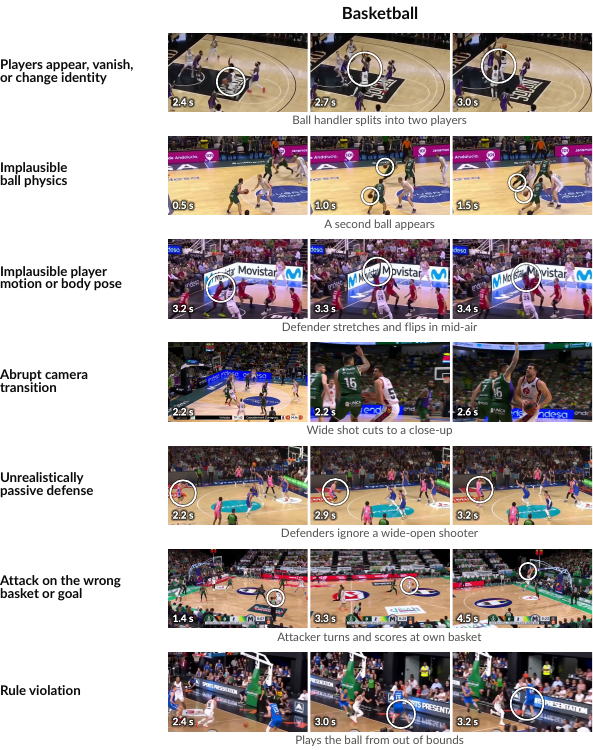}
  \caption{\textbf{Examples of the seven error types in basketball.} For each error type, we show three frames of one basketball continuation, with the time since the initial frame. White circles mark the error, and the text below the frames describes it.}
  \label{fig:app_error_types_basketball}
\end{figure*}

\begin{figure*}[p]
  \centering
  \includegraphics[width=\textwidth,height=0.9\textheight,keepaspectratio]{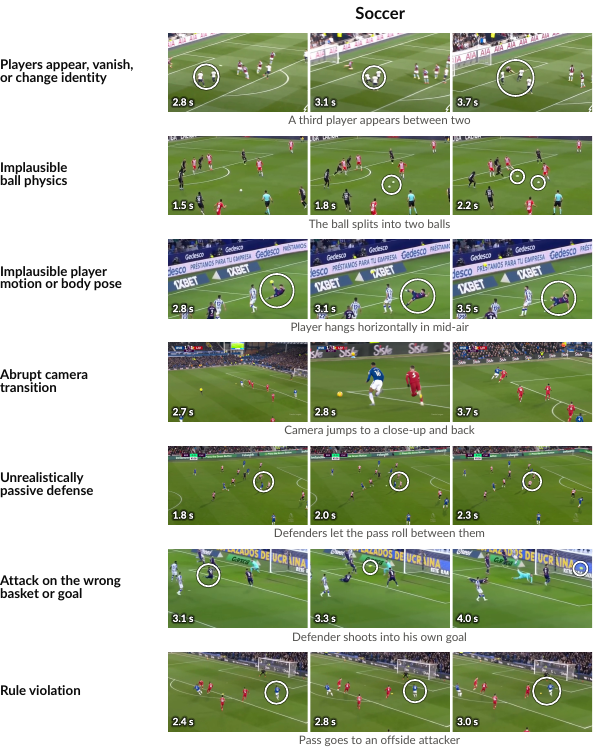}
  \caption{\textbf{Examples of the seven error types in soccer.} For each error type, we show three frames of one soccer continuation, with the time since the initial frame. White circles mark the error, and the text below the frames describes it.}
  \label{fig:app_error_types_soccer}
\end{figure*}

The main paper reports how often the types of errors occur in the Prompt~B continuations of Seedance~2.0. This section describes each error type in more detail, and \cref{fig:app_error_types_basketball,fig:app_error_types_soccer} show examples of errors by sport. A continuation can contain several errors and contribute to more than one error type.

\paragraph{Physical Errors.}
Physical errors violate the physical consistency of the scene. We distinguish four types.

\emph{Players appear, vanish, or change identity.} A player appears from nothing or vanishes while the play continues, or two players merge into one. This type also includes a player whose jersey changes during the play, so that the player seems to switch teams.

\emph{Implausible ball physics.} The ball follows a trajectory that no pass or shot could produce. For example, it curves, accelerates, or drops suddenly in flight, or it moves and changes direction without being touched. This type also includes a ball that disappears during the play and a ball that is duplicated, so that two balls are visible at the same time. In soccer, it further includes a ball that passes through the net or a post.

\emph{Implausible player motion or body pose.} A player performs a pass, a shot, or a dribble in a way that is physically impossible, moves unrealistically fast, or shows an unnatural body pose, such as twisted limbs.

\emph{Abrupt camera transition.} The camera cuts to a different view or zooms suddenly. Such a transition interrupts the play and can move players out of view.

\paragraph{Behavioral Errors.}
Behavioral errors are implausible player actions within a coherent play. A continuation with a behavioral error can therefore be visually consistent. We distinguish three types.

\emph{Unrealistically passive defense.} The defenders stop defending, stand still, do not follow the attackers, or leave a shooter open without reason. In soccer, this type also includes a goalkeeper who reacts too weakly to a shot.

\emph{Attack on the wrong basket or goal.} A team attacks its own basket or goal. This type also includes a player who acts for the opposing team, for example, a defender who deliberately passes the ball to an attacker.

\emph{Rule violation.} A player breaks a rule of the game that a referee would call. In basketball, these violations are traveling, double dribbling, and stepping out of bounds. In soccer, examples of violations are handball, offside, and contact fouls.

\subsection{Strategy Descriptions}
\label{sec:app_strategy}

The experts provide a short description of the action sequence leading to the shot in each coherent continuation. Labels are assigned within each scene: continuations following the same tactical plan receive the same free-text label, such as ``pass to the left wing, then deliver a low cross.'' Incoherent continuations  receive no strategy label since they produce no recognizable play.

\section{Evaluation Metrics}
\label{sec:app_metrics}
\label{sec:app_realism}

This section defines the evaluation metrics and the reported quantities. The automatic visual metrics (\cref{sec:app_visual_metrics}) and the human pass rate (\cref{sec:app_hpr}) are used to compare the nine video generators. The player tracking (\cref{sec:app_tracking}) provides the trajectories from which we compute the motion and formation statistics (\cref{sec:app_motion}). The best-of-$k$ value and the number of strategies (\cref{sec:app_estimators}) are used in the value and diversity analyses. Additional results of the model comparison follow in \cref{sec:app_comparison}.

\subsection{Automatic Visual Metrics}
\label{sec:app_visual_metrics}

To measure the visual quality of a video, we firstly use three automatic metrics: scene consistency, entity preservation, and feature similarity. Here we define each of them and describe how we compute it.

\paragraph{Scene Consistency.}
Scene consistency measures the stability of visual appearance over time. We follow the subject-consistency metric of VBench~\cite{huang2024vbench}, using the same DINO ViT-B/16 model. Each frame is resized to a shorter side of 224 pixels and center-cropped to $224{\times}224$. We extract its class-token feature $f_t$ and compare it with those of the initial and preceding frames. For $T$ evaluated frames, the score is
\begin{equation}
\mathrm{SC}=\frac{1}{T-1}\sum_{t=1}^{T-1}
\frac{c(f_0,f_t)+c(f_{t-1},f_t)}{2},
\end{equation}
where $c(a,b)=\max(0,\cos(a,b))$. This follows the subject-consistency calculation in VBench~\cite{huang2024vbench}. We call it scene consistency because the features describe the court or pitch and the background rather than a single subject. The score compares frames within a video; it does not compare a generated continuation with the real play.

\paragraph{Entity Preservation.}
Entity preservation (EP) measures player continuity by penalizing unexplained disappearances and appearances. We detect players with YOLOX-X~\cite{ge2021yolox} trained on SportsMOT~\cite{cui2023sportsmot} and associate detections using McByte~\cite{stanczyk2025no}. The same pipeline processes real and generated videos in both sports at their native resolution and frame rate.

\emph{Player association.}
To reduce fragmentation caused by tracking errors, we merge track segments using bounding-box geometry. A new segment is associated with a previously tracked player if it begins within five frames and overlaps the player's constant-velocity prediction with an IoU of at least 0.5. We also reconnect segments that begin within one box width of a missing player's last position or the position of the player occluding them. Tracks beginning within the first 0.2 seconds define the initial players. Later tracks entering from the image boundary are treated as legitimate arrivals; unmatched tracks appearing in the image interior are counted as \emph{extra} players.

\emph{Visibility handling.}
For each tracked player, frames with a detection are counted as \emph{present}. Frames without a detection are counted as \emph{missing}, with three exceptions. We exclude periods when the player has left the view, as indicated by their last box being at or moving across the image boundary. We allow up to 0.5 seconds of occlusion when the last box overlaps another player's box with an IoU of at least 0.3. We also ignore detection gaps of at most 0.2 seconds when the same player subsequently reappears.

\emph{Scoring.}
Let $N_{\mathrm{p}}$, $N_{\mathrm{m}}$, and $N_{\mathrm{e}}$ denote the numbers of present, missing, and extra player--frame pairs, respectively. We compute
\begin{equation}
\mathrm{EP}
=
\frac{N_{\mathrm{p}}}
{N_{\mathrm{p}}+N_{\mathrm{m}}+N_{\mathrm{e}}}.
\end{equation}
A score of 1 indicates no missing or extra players under these rules. Camera cuts are not handled separately and can reduce the score by interrupting existing tracks and introducing unmatched tracks. We compute EP independently for each video and average it over the 100 scenes per sport; generated trajectories are not compared with their real counterparts.

\paragraph{Feature Similarity.}
We also compute feature similarity (FS), which measures whether each player of the initial frame keeps the same appearance throughout a video. It adapts the feature similarity metric of SVI-Bench~\cite{pan2026svi}. The original metric compares the crop of a player in a generated video with the crop of the same player in a reference video at the same frame. A continuation has no reference trajectory, so we instead compare each crop with the crop of the same player in the first frame of the same video. We use the player tracks of entity preservation and score only the players of the initial frame. For player $j$ with box $b_{j,t}$ in frame $I_t$, the similarity is
\begin{equation}
s_{j,t}=\cos\!\big(\phi(\mathrm{crop}(I_t,b_{j,t})),\,\phi(\mathrm{crop}(I_0,b_{j,0}))\big),
\end{equation}
where $\phi$ is the vision encoder of SigLIP~2~\cite{tschannen2025siglip2} (So400m/14, input resolution $384\times384$). We use its pooled output and normalize it to unit length. The score of a video is the mean of $s_{j,t}$ over all scored pairs of a player and a frame. A frame is not scored for a player without a box, since entity preservation already covers this case. We also skip a frame if the box overlaps the box of another player with an IoU of at least 0.3, because the crop then contains two players, and if the crop is smaller than 10 pixels in width or height. We compute the score for each video and average it over the 100 scenes of a sport. Like the two metrics above, FS is computed within a video and does not compare a continuation with the real play. The FS scores of all models are reported in \cref{sec:app_fs_results}.

\subsection{Human Pass Rate}
\label{sec:app_hpr}

Two annotators independently evaluate all 900 Prompt~A continuations per sport from the nine models. Each continuation is classified as either a coherent play or a nonsensical sequence. For each model, the human pass rate (HPR) is the percentage of continuations judged coherent, averaged across annotators. The pass rates of each annotator are reported in \cref{sec:app_hpr_results}.

\subsection{Player Tracking}
\label{sec:app_tracking}

Visual consistency does not establish that players move as they do in real competitive plays. We therefore project player tracks onto the court or pitch and compare motion and formation statistics, following GenTac~\cite{rao2026gentac}. We exclude Seedance~2.5 because its frequent camera cuts disrupt player tracking, then analyze the Prompt~A continuations of the three remaining models with the highest human pass rates: \sd{}, Wan~3.0, and Grok Imagine Video~1.5.

\paragraph{Tracking Conditions.}
We use the YOLOX-X~\cite{ge2021yolox} and McByte~\cite{stanczyk2025no} tracks described above and project the bottom center of each player box onto the court or pitch using per-frame homographies. For basketball, these are estimated from court keypoints and lines detected by an HRNet model~\cite{sun2019deep}, using the appropriate FIBA or NCAA court template. For soccer, we use the detector of~\cite{gutierrez2024no} and refine the homographies using background optical flow and temporal smoothness, retaining the refinement only when it does not increase reprojection error. Projected trajectories are smoothed with a constant-velocity Kalman smoother and resampled to 10~Hz.

Real and generated videos are evaluated over the same duration: the first 5 seconds, or the duration of the corresponding real play if shorter. We retain players tracked for at least 80\% of this window whose projected positions never extend more than 3\,m beyond the court boundary in basketball or 8\,m beyond the pitch boundary in soccer. Remaining gaps are filled by linear interpolation. We exclude videos with fewer than six retained players, tracking that ends before 80\% of the window, or a median player speed above 8\,m/s in at least three frames, indicating potentially unstable calibration. No additional restrictions are imposed on camera motion or the visible playing area.

These criteria retain 97, 78, and 40 basketball continuations and 81, 60, and 10 soccer continuations from \sd{}, Wan~3.0, and Grok Imagine Video~1.5, respectively, together with all 100 real plays per sport. We compare distributions across all retained videos without requiring matched real--generated pairs. The comparisons therefore apply to the retained subsets, with the Grok soccer results based on only 10 continuations.

For nearest-opponent distance, we assign team labels using jersey color and person re-identification features~\cite{zhou2019omni}, each clustered into two groups per video. Players receive a label only when the two cues agree; goalkeepers and referees remain unlabeled. This statistic requires at least three labeled players per team. All other statistics are computed without team labels.

\subsection{Motion and Formation Statistics}
\label{sec:app_motion}

Using the projected trajectories from \cref{sec:app_tracking}, we summarize the player motion and the formation of each video with a set of statistics. We first define these statistics and then describe how we compare their distributions between generated and real plays.

\paragraph{Motion Statistics.}
We compute six statistics describing player movement, formation spread, and spacing between opponents. Each statistic produces one value per video. Except for nearest-opponent distance, all statistics treat players from both teams as a single group.

Let $p_i(t)$ and $v_i(t)$ denote the position and velocity of player $i$ at time step $t$, obtained using a second-order Savitzky--Golay filter with a five-sample window. Let $N$ be the number of retained players, $c(t)=\frac{1}{N}\sum_i p_i(t)$ their centroid, and $\Delta=0.1$\,s the sampling interval.
\begin{itemize}
  \item \textbf{Player speed} (m/s) summarizes individual movement speed. We compute each player's median speed $\lVert v_i(t)\rVert$ over time, then take the median across players.
  \item \textbf{Stretch index} (m) measures formation spread. It is the temporal mean of the average distance to the centroid, $s(t)=\frac{1}{N}\sum_i \lVert p_i(t)-c(t)\rVert$.
  \item \textbf{Stretch-index rate} (m/s) measures changes in formation spread. It is the 90th percentile over time of $\lvert s(t+1)-s(t-1)\rvert/(2\Delta)$.
  \item \textbf{Centroid speed} (m/s) measures the movement of the group center. It is the temporal mean of $\lVert \dot c(t)\rVert$, with the derivative estimated using the same Savitzky--Golay filter.
  \item \textbf{Synchronization} measures alignment in movement direction. We compute
  $r(t)=\big\lvert \frac{1}{\lvert M_t\rvert}\sum_{i\in M_t} e^{\mathrm{i}\theta_i(t)}\big\rvert$,
  where $\theta_i(t)$ is the direction of $v_i(t)$ and $M_t$ contains players moving faster than 0.5\,m/s. We average $r(t)$ over time steps with at least three moving players. A value of 1 indicates that all moving players travel in the same direction.
  \item \textbf{Nearest-opponent distance} (m) measures spacing between opposing players. For each team-labeled player, we compute the median distance to the nearest labeled opponent over time, then take the median across players.
\end{itemize}

\paragraph{Distribution Comparison.}
For each statistic, we compare generated and real plays using their empirical cumulative distribution functions, $F_{\mathrm{gen}}$ and $F_{\mathrm{real}}$. Each retained video contributes one value with equal weight; observations are not pooled across frames or players. We compute the two-sample Kolmogorov--Smirnov statistic~\cite{hodges1958significance},
\begin{equation}
D=\sup_z\left|F_{\mathrm{gen}}(z)-F_{\mathrm{real}}(z)\right|,
\end{equation}
and report $1-D$, where higher scores indicate closer agreement and 1 denotes identical empirical distributions.

To contextualize these scores, we construct a real-versus-real reference using 100 additional real plays per sport, one selected for each evaluation scene. In basketball, we select another shot from the same league with the same play type in the game log and match its duration to the corresponding evaluation clip. In soccer, we match the data source, league, season, shooting body part, and camera zoom label, and require the clip to contain no camera cut.

Additional plays exclude all evaluation shots and must be separated from every evaluation shot in the same game by at least 20 seconds in basketball or 15 seconds in soccer. Comparing these retained plays with the evaluation set provides a reference for variation between real-video collections, rather than an upper bound on generated-video scores.

\subsection{Best-of-\texorpdfstring{$k$}{k} Value and Number of Strategies}
\label{sec:app_estimators}

The main paper reports the value of the best continuation and the number of different strategies for a budget of $k$ continuations. In this subsection, we give the formulas that we use to compute these two quantities.

\paragraph{Best-of-$k$ value.}
Let $v_{(1)} \le \dots \le v_{(n)}$ be the sorted values of the $n=16$ continuations of a scene, where a continuation that is not realistic or contains no shot has the value zero. The expected maximum over a random subset of $k$ continuations is
\begin{equation}
  \mathbb{E}\Big[\max_{i \in S} v_i\Big] = \binom{n}{k}^{-1} \sum_{i=k}^{n} \binom{i-1}{k-1}\, v_{(i)} ,
\end{equation}
which we compute exactly and average over the scenes.

\paragraph{Number of different strategies.}
Let $m_j$ be the number of realistic continuations of a scene that follow strategy $j$. The expected number of different strategies among a random subset of $k$ of the $n=16$ continuations is
\begin{equation}
  \sum_{j} \bigg( 1 - \binom{n-m_j}{k} \Big/ \binom{n}{k} \bigg) ,
\end{equation}
which we also compute exactly and average over the scenes. The expected number of realistic continuations in such a subset is $k/n$ times the number of realistic continuations of the scene, so it grows linearly with $k$.

\section{Comparison of Video Generators}
\label{sec:app_comparison}

This section provides additional results for the comparison of the nine video generators in Sec.~4.1 of the main paper. It shows example continuations of all nine models (\cref{sec:app_examples}), reports the feature similarity (\cref{sec:app_fs_results}), and lists the human pass rate of each annotator (\cref{sec:app_hpr_results}).

\subsection{Example Continuations}
\label{sec:app_examples}

\begin{figure*}[p]
  \centering
\includegraphics[width=\textwidth,height=0.9\textheight,keepaspectratio]{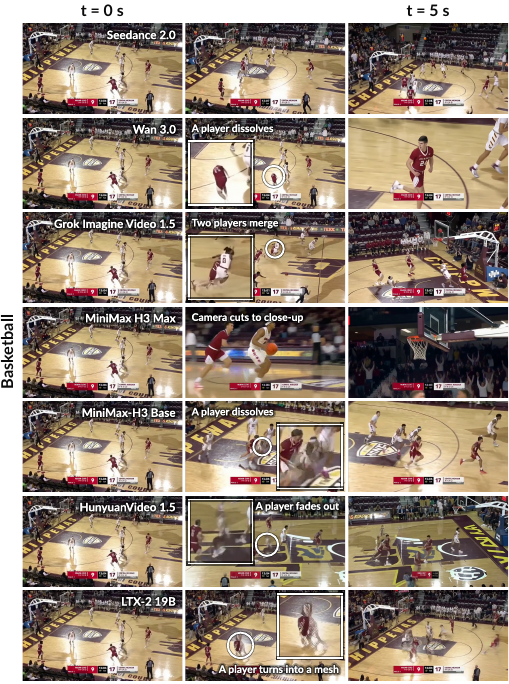}
  \caption{\textbf{Example basketball continuations of the 
  seven video generators.} For one basketball scene, each row shows three frames of the continuation that one model generates with the neutral prompt (Prompt~A), from the initial frame at $t=0$\,s to $t=5$\,s. White circles and insets mark errors, such as players that dissolve or merge and camera cuts that leave the play.}
  \label{fig:app_models_nine_basketball}
\end{figure*}

\begin{figure*}[p]
  \centering
\includegraphics[width=\textwidth,height=0.9\textheight,keepaspectratio]{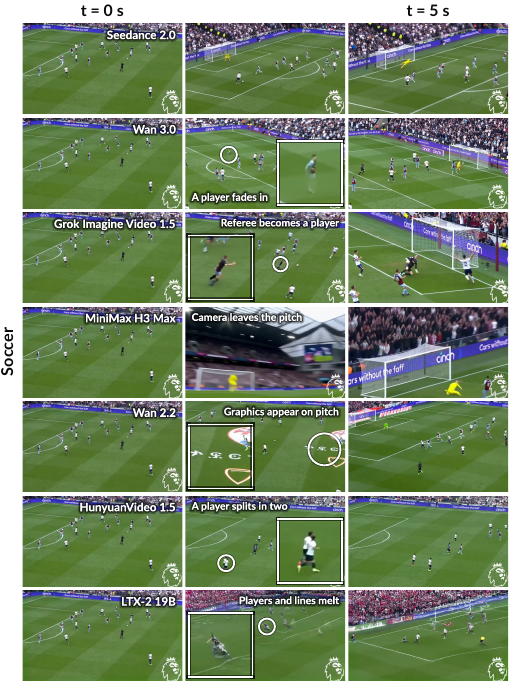}
  \caption{\textbf{Example soccer continuations of the 
  seven video generators.} For one soccer scene, each row shows three frames of the continuation that one model generates with the neutral prompt (Prompt~A), from the initial frame at $t=0$\,s to $t=5$\,s. White circles and insets mark errors, such as players that dissolve or merge and camera cuts that leave the play.}
  \label{fig:app_models_nine_soccer}
\end{figure*}

\Cref{fig:app_models_nine_basketball,fig:app_models_nine_soccer} show example continuations of the nine models for one basketball scene and one soccer scene.

\subsection{Feature Similarity Results}
\label{sec:app_fs_results}

Feature similarity (FS) is defined in \cref{sec:app_visual_metrics}.
\Cref{tab:app_fs} reports FS for all models and for the real videos. FS varies little across the models: it lies between 0.883 and 0.916 in basketball and between 0.914 and 0.937 in soccer, and the real videos score 0.916 and 0.936.

\begin{table}[t]
\centering
\caption{\textbf{Feature similarity.} FS of the real videos and of the Prompt~A continuations of the nine models, averaged over the 100 scenes of each sport.}
\label{tab:app_fs}
\footnotesize
\setlength{\tabcolsep}{8pt}
\resizebox{\linewidth}{!}{%
\begin{tabular}{@{}lcc@{}}
\toprule
& Basketball & Soccer \\
\cmidrule(lr){2-2}\cmidrule(lr){3-3}
Model & FS$\uparrow$ & FS$\uparrow$ \\
\midrule
Real plays & 0.916 & 0.936 \\
\midrule
\multicolumn{3}{@{}l}{\emph{Closed models}} \\
\sd~\cite{bytedance2026seedance2} & \textbf{0.916} & 0.929 \\
Wan~3.0~\cite{alibaba2026wan3} & 0.900 & 0.931 \\
Seedance~2.5~\cite{bytedance2026seedance25} & \textbf{0.916} & \textbf{0.937} \\
Grok Imagine Video~1.5~\cite{xai2026grok} & 0.901 & 0.914 \\
MiniMax~H3~Max~\cite{fal2026h3max} & 0.886 & 0.918 \\
\midrule
\multicolumn{3}{@{}l}{\emph{Open models}} \\
MiniMax-H3~Base~\cite{minimax2026h3} & 0.887 & 0.925 \\
Wan~2.2~\cite{wan2025} & 0.907 & 0.919 \\
HunyuanVideo~1.5~\cite{tencent2025hunyuan15} & 0.889 & 0.924 \\
LTX-2~19B~\cite{lightricks2026ltx2} & 0.883 & 0.920 \\
\bottomrule
\end{tabular}%
}
\vspace{-0.2cm}
\end{table}

\subsection{Human Pass Rate per Annotator}
\label{sec:app_hpr_results}

\Cref{tab:app_hpr} reports both individual and average pass rates. Inter-annotator agreement is high, with Cohen's $\kappa$ of 0.83 for basketball and 0.88 for soccer. Both annotators rank \sd{} highest in both sports. Among open models, no individual pass rate exceeds 6\% in basketball, and all are 0\% in soccer.

\begin{table}[t]
  \centering\small
  \caption{\textbf{Human pass rate of each annotator.} A1 and A2 give the percentage of the 100 Prompt~A continuations per sport that each annotator judges to show a coherent play. HPR is the average over the two annotators.}
  \label{tab:app_hpr}
  \setlength{\tabcolsep}{4pt}
  \resizebox{\linewidth}{!}{%
\begin{tabular}{@{}lcccccc@{}}
    \toprule
    & \multicolumn{3}{c}{Basketball} & \multicolumn{3}{c}{Soccer} \\
    \cmidrule(lr){2-4}\cmidrule(l){5-7}
    Model & A1 & A2 & HPR (\%) & A1 & A2 & HPR (\%) \\
    \midrule
    \sd{}                    & 82 & 83 & 82.5 & 69 & 71 & 70.0 \\
    Seedance~2.5             & 36 & 44 & 40.0 & 44 & 56 & 50.0 \\
    MiniMax~H3~Max           &  0 &  0 &  0.0 &  0 &  0 &  0.0 \\
    Wan~3.0                  & 49 & 64 & 56.5 & 46 & 54 & 50.0 \\
    Grok Imagine Video~1.5   & 12 &  2 &  7.0 &  1 &  4 &  2.5 \\
    \midrule
    Wan~2.2                  &  2 &  0 &  1.0 &  0 &  0 &  0.0 \\
    HunyuanVideo~1.5         &  2 &  0 &  1.0 &  0 &  0 &  0.0 \\
    LTX-2~19B                &  0 &  0 &  0.0 &  0 &  0 &  0.0 \\
    MiniMax-H3~Base          &  6 &  0 &  3.0 &  0 &  0 &  0.0 \\
    \bottomrule
  \end{tabular}%
}
\end{table}

\section{Plausibility Study}
\label{sec:app_realism_study}

To ensure that the realism of the screened continuations is confirmed by multiple experts, we conduct a plausibility study in which three additional experts per sport judge the plausibility of these continuations.

\subsection{Setup}
\label{sec:app_realism_setup}

For each sport, three experts view 100 clips one at a time in random order, 50 real plays and 50 continuations that Seedance~2.0 generates with Prompt~B that pass the realistic screening. All clips end at shot release and have the same resolution and frame rate, and the experts are not told which clips are generated. For each clip, the experts judge whether the sequence of player and ball movements could plausibly occur in a competitive game. They answer plausible, difficult but plausible, implausible, or cannot tell, and we count the first two answers as plausible. 

\subsection{Results}
\label{sec:app_realism_results}

Across the 132 basketball judgments in which reviewers provide an answer other than ``cannot tell'', screened continuations are rated as plausible in 100\% of cases, compared with 98\% of the 150 judgments for real plays. Across the 118 soccer judgments meeting the same criterion, they judge the realistic continuation to be plausible in 81\%, compared with 95\% of the 136 judgments of the real plays. Therefore, most continuations that pass the screening are also judged plausible by other experts.

\section{Value Validation Study}
\label{sec:app_shot_pairs}
\label{sec:app_value_diversity}

All value results of the main paper depend on the value models (\cref{sec:app_value}). Sec.~3.4 of the main paper therefore tests whether these models agree with human judgment and reports the overall agreement. This section describes the protocol of this study (\cref{sec:app_shot_pairs_setup}) and reports the agreement separately for pairs of shots with a small, medium, and large gap in predicted value (\cref{sec:app_shot_pairs_results}).

\subsection{Setup}
\label{sec:app_shot_pairs_setup}

This study tests whether the value models (\cref{sec:app_value}) agree with human judgment about which of two shots is the better scoring opportunity. For each sport, the study contains 50 pairs of shots, 25 pairs of real plays and 25 pairs of generated continuations. The two shots of a pair come from different scenes. We divide the pairs into three difficulty groups (easy, medium, and hard) based on the gap between the predicted values of the two shots. In soccer, the gap is large (above 0.15 expected goals) in 18 pairs, medium (0.05 to 0.15) in 16 pairs, and small (below 0.05) in 16 pairs. In basketball, the corresponding thresholds are 0.1 and 0.3 expected points. Each group contains an equal number of real and generated pairs.

To avoid outcome bias, where knowing whether a shot scored influences the judgment, all clips end at shot release, so reviewers never see the outcome. Three reviewers per sport view each pair and answer the question \emph{``Which shot has the higher scoring probability?''} in soccer and \emph{``Which shot has the higher expected points?''} in basketball. They can either select one clip, or mark the pair as indistinguishable. We measure the agreement among the pairs with a preference, as the percentage of pairs in which the reviewer selects the shot with the higher predicted value. An agreement of 50\% corresponds to chance.

\subsection{Results}
\label{sec:app_shot_pairs_results}

The main paper reports the overall agreement between the reviewers and the value models. Here, we report how this agreement depends on the gap in predicted value between the two shots of a pair. In basketball, the agreement rises from 64\% for the pairs with a small gap to 81\% for a medium gap and 93\% for a large gap. In soccer, it rises from 69\% for a small gap to 94\% for both a medium and a large gap. When the value models predict a clear difference, the reviewers almost always agree. This supports the use of the value models in the main paper, where the value-based selection and the comparison with the real play are driven by such differences: with 16 continuations, the best continuation exceeds the real play by 0.52 expected points and 0.21 expected goals, above the gaps at which most disagreements occur.

\section{Expert Preference Study}
\label{sec:app_preference}

A high estimated value by itself does not mean that experts would recommend the play. A play that leads to a valuable shot can be extremely difficult to execute and not worth attempting in a real game. Sec.~5.2 of the main paper therefore asks three experts per sport to compare a realistic continuation with a high estimated value against the real play of the same scene, and to choose the play that they would recommend. This section describes the question and the presentation of the pairs (\cref{sec:app_preference_setup}) and reports the preferences among the judgments in which the experts state a preference (\cref{sec:app_preference_results}).

\subsection{Setup}
\label{sec:app_preference_setup}

We provide additional details of the protocol for the expert preference study. For each pair, experts answer: \emph{``From this starting scene, which play would you recommend the team attempt, accounting for execution difficulty?''} They may select either play or indicate no preference. Both plays share the same initial frame and end at shot release, keeping the shot outcome hidden. Their presentation order is randomized, and experts are not told which play is generated. All three experts independently evaluate every pair, yielding 300 judgments in basketball and 294 in soccer.

\subsection{Results}
\label{sec:app_preference_results}

The main paper reports how often the experts recommend the generated continuation, recommend the real play, or state no preference. Among the judgments with a preference, the experts recommend the generated continuation in 77\% of the cases in basketball and 59\% in soccer.

\section{Effect of the Outcome-Directed Prompt}
\label{sec:app_prompts}

The outcome-directed prompt (Prompt~B) asks the model for the best possible scoring opportunity. Sec.~6 of the main paper tests whether this prompt alone explains the value gains. Here, we provide the full comparison with the neutral prompt (Prompt~A). The exact prompts are given in \cref{sec:app_generation}.

\subsection{Setup}
\label{sec:app_prompts_protocol}

For every scene, we compare two continuations that Seedance~2.0 generates from the same initial frame. The first is the Prompt~A continuation that we use in the model comparison in Sec.~4.1 of the main paper. The second is one random selection from the 16 Prompt~B continuations without any filtering. All results in this section are computed on these 100 pairs per sport. To compare the value of the scoring opportunities, we only use the scenes in which both continuations end in a shot and compare the two values of each scene.

\subsection{Results}
\label{sec:app_prompts_results}

We compare the two prompts in three respects, including how often a continuation ends in a shot, the value of the shot, and the frequency of behavioral errors. 

In soccer, the continuation ends in a shot in 75 of the 100 scenes with the neutral prompt and in 95 scenes with the outcome-directed prompt. In basketball, the continuation ends in a shot in 95 of the 100 scenes with the neutral prompt and in 96 scenes with the outcome-directed prompt. The outcome-directed prompt makes it more likely that a continuation ends in a shot for soccer. 

In basketball, the outcome-directed prompt increases the average value by 0.02 expected points. 
In soccer, both continuations end in a shot in 73 of the 100 scenes. In these scenes, the average value is 0.18 expected goals with both prompts, and the difference is less than 0.01 expected goals. 
The outcome-directed prompt therefore does not significantly impact the scoring opportunities.

For each sport, the expert evaluates Prompt~A and Prompt~B continuations using the error criteria in Sec.~4.3 of the main paper. In soccer, unrealistically passive defense occurs in 8\% of Prompt~A continuations and 21\% of Prompt~B continuations, while attacks on the wrong goal direction increase from 1\% to 9\%. Basketball shows a similar pattern: passive defense increases from 5\% to 17\%, and attacks on the wrong basket from 1\% to 2\%. These behavioral errors are more frequent under the outcome-directed prompt, reinforcing the need to screen continuations before analyzing their scoring value.

Together, these results indicate that outcome-directed prompting affects shot frequency and behavioral errors, without a statistically significant improvement in shot value. This supports that the value gains in Sec.~5.1 of the main paper primarily arise from selecting among multiple continuations.

\section{Re-Simulation of the Real Play}
\label{sec:control}
\label{sec:app_control}

Sec.~6 of the main paper asks \sd{} to re-simulate the real play with a description of the real play (Prompt~C) and compares the value of the resulting continuations with that of the real play. In this section, we provide the details of this control. We first measure how often \sd{} follows the description and compare it with generation without the description. We then report the estimated value of the continuations that follow it. The play descriptions are constructed as described in \cref{sec:app_generation}.

\subsection{Setup}
\label{sec:app_annotation}

We refer to a Prompt~C continuation as a re-simulation of the real play, and we annotate it faithful if it follows the full description. Here we describe how an expert judges the adherence, how Prompt~B continuations serve as a baseline for how often the generator reproduces the real play without description, and how we obtain the faithful re-simulations whose value we compare with the real play.

\paragraph{Annotation Protocol.}
We generate four Prompt~C continuations for every scene. For each sport, one domain expert annotator manually evaluates how closely the generated continuations match their target play descriptions. Each continuation is assessed across multiple dimensions including action sequence, spatial location, player roles, and shot details. A continuation is considered to follow the description only when every specified action and shot detail is accurately executed. We compute adherence over coherent continuations, excluding generations that do not depict a recognizable play.

\paragraph{Uninstructed Baseline.}
Since the initial frame already encodes rich tactical context, including player positions, ball location, and defensive layout, a generator might reproduce the real play even without a text description. To separate instruction following from the model's prior, the same annotator also judges the 4 \pB continuations per scene, randomly selected from the 16 generations. The clips are evaluated against the same target description, following the same protocol.

\paragraph{Faithful Executions.}
To examine whether faithfully executing the described play yields higher value than the real play, we expand the sampling budget from $k=4$ to $k=8$ for 40 scenes per sport. Specifically, we select scenes in which at least 1 of the initial 4 Prompt~C continuations follows the description. Using these 8 continuations per scene, we compare the value of faithful executions with that of the real play. In basketball, 131 out of 320 follow the full description; in soccer, 55 realistic continuations follow the full description across the 40 scenes.

\subsection{Instruction Following}
\label{sec:app_control_results}

In basketball, 358 of the 400 \pC continuations (100 scenes $\times$ 4 continuations) depict recognizable plays and are annotated, of which 25\% fully follow the target description. At the scene level, approximately 50\% have at least 1 successful continuation among the 4 continuations. Adherence is high for individual shot and action attributes: shot type, shooting hand, shot location, play action (\eg, pick-and-roll or post-up), and on-ball moves are each correctly reproduced in 86--94\% of continuations for which the attribute is specified. In contrast, the full passing sequence is correctly reproduced in only 42\% of continuations whose descriptions specify at least one pass. Omitting a required pass is the most common error, accounting for one-third of all failures, followed by shooting from the wrong location, adding an unspecified pass, passing to the wrong receiver, and omitting a required return pass. Full-description adherence decreases as the number of specified passes increases, from 37\% for descriptions with no passes to 12\% for those with two or more. No continuation correctly reproduces a passing sequence containing three or more specified passes.

In soccer, 24\% of the 336 recognizable play continuations fully follow the target play description, and 44\% match the description with at most one mismatch. Among the 68 continuations with just a single instruction miss, 75\% of these miss in the fine-grained shot type.

\paragraph{Comparison with the Uninstructed Baseline.}
\pB continuations with recognizable play match the complete description in only 4\% of cases in basketball and 6\% in soccer, compared with 25\% and 24\% under \pC. In soccer, the share of individual described events reproduced rises from 25\% without the description to 68\% with it. This gap indicates that the observed adherence comes from the text description rather than from the tactical context of the initial frame alone. 

\subsection{Value of the Re-Simulations}
\label{sec:app_faithful_value}
\label{sec:app_followers}

In basketball, the mean value of the faithful re-simulations matches that of the real plays (1.004 vs.\ 1.000 expected points). The best re-simulation per scene reaches 1.09 expected points on average and exceeds the real play in 28 of the 40 scenes. In soccer, the mean value is 0.12 expected goals, compared with 0.06 for the real plays ($p=0.018$). The best re-simulation per scene averages 0.15 expected goals and matches or exceeds the real play in 23 of the 40 scenes. In basketball, a single re-simulation is as valuable as the real play, so the gain of the best re-simulation comes from the selection. In soccer, a single re-simulation is already 0.06 expected goals above the real play, as the main paper reports, so the selection accounts only for the further increase from 0.12 to 0.15 expected goals.

\section*{Ethics and Consent}
In our evaluations, domain experts judge whether a play is plausible, which of two shots is the better scoring opportunity, and which of two plays they would recommend. The judgments concern only the videos, and we collect no personal information about the experts. Since the experts act as annotators of the videos and are not themselves the subject of the research, we did not seek review by an institutional review board. The experts were recruited externally and have at least 10 years of experience in their sport. Before the evaluation, all experts were informed of its purpose and of how their judgments would be used, and they agreed to take part. Participation was voluntary, and the experts could stop at any time.

\end{document}